\pdfoutput=1

\documentclass[10pt,twocolumn,letterpaper]{article}

\usepackage[pagenumbers]{cvpr} %
\usepackage{algorithm}
\usepackage{algpseudocode}
\usepackage{caption}
\usepackage{float}
\usepackage{comment}

\usepackage{booktabs}
\usepackage{multirow}
\usepackage{capt-of}
\usepackage{placeins}    %
\usepackage[T1]{fontenc}
\usepackage{macros}

\definecolor{cvprblue}{rgb}{0.21,0.49,0.74}
\usepackage[pagebackref,breaklinks,colorlinks,allcolors=cvprblue]{hyperref}

\def\confName{CVPR}
\def\confYear{2027}

\title{CodedHDR: Single-Shot HDR from Coded Frames}

\author{Peiran Li$^{1*}$ \quad Rohit Banerjee$^{2*}$ \quad Christopher Metzler$^{3}$ \quad Sotiris Nousias$^{2}$ \quad Adithya Pediredla$^{1}$\\
$^{1}$Dartmouth College \qquad $^{2}$Purdue University \qquad $^{3}$University of Maryland}

\begin{document}
\addtocontents{toc}{\protect\setcounter{tocdepth}{-1}}
\twocolumn[{%
\renewcommand\twocolumn[1][]{#1}%
\maketitle
\begin{center}
  \includegraphics[width=\textwidth]{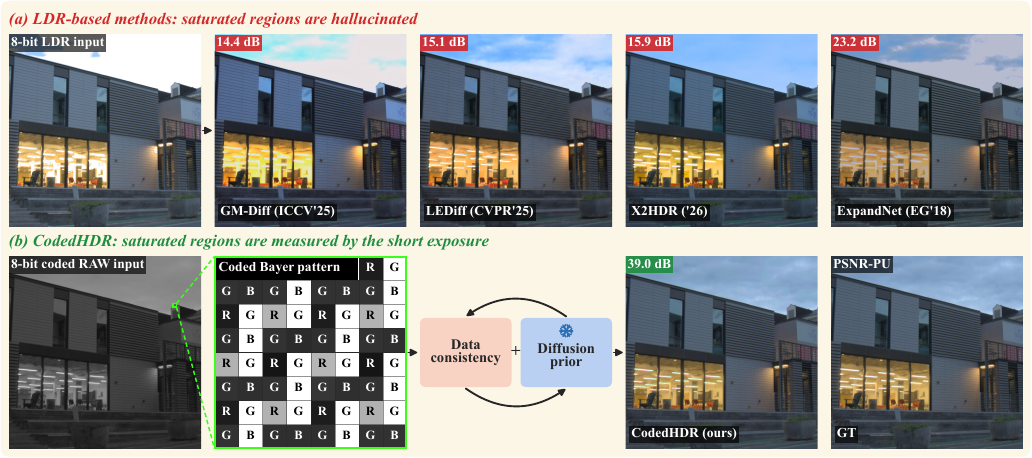}
    \captionof{figure}{\textbf{Single-shot HDR from a coded frame}. \method recovers HDR radiance from one coded RAW frame by pairing a pretrained diffusion prior with a physics-informed likelihood. (a)~Given one 8-bit sRGB LDR image, existing methods must hallucinate every region that saturates, here the sky. (b)~In the coded frame, the long-exposure pixels saturate in the same regions but the short-exposure pixels still measure them, so \method reconstructs the sky from measurements. Numbers are PSNR-PU against the ground truth (GT).}
\label{fig:teaser}
\end{center}

}]
{\renewcommand{\thefootnote}{$*$}\footnotetext{Equal contribution.}}
\begin{abstract}

We present CodedHDR, a single-shot high dynamic range (HDR) imaging technique that reconstructs scene radiance from one coded RAW frame, which interleaves long- and short-exposure pixels.
Existing single-shot methods either convert one low dynamic range (LDR) image to HDR, relying on learned priors to hallucinate the content lost to clipping and noise, or recover HDR from a coded exposure by interpolation or with hand-crafted priors, which lose fine detail.
CodedHDR pairs a pretrained diffusion prior with a physics-informed likelihood that models signal- and exposure-dependent noise and saturation.
On synthesized coded frames, it improves PSNR-PU by 11.0 dB over the best LDR-based method and by 3.1 dB over the best coded-exposure method.
By further modeling scene motion during the long exposure, CodedHDR recovers sharp HDR video and, on rendered clips, improves PSNR-PU by 6.9 dB over the best LDR-to-HDR video method and by 3.1 dB over HDRFlow, which merges three alternating-exposure frames.
To validate our approach on real data, we capture and release 27 coded RAW videos from a Sony IMX378.
Code and data are available at \url{https://github.com/Prsteps/CodedHDR}.

\end{abstract}

\vspace{-12pt}
\section{Introduction}
\label{sec:introduction}

Real-world scenes often exhibit a wider range of radiance than conventional cameras can capture in a single exposure. Long exposures reveal shadow details but saturate bright regions, whereas short exposures preserve bright regions but suffer from noisy shadows. High dynamic range (HDR) imaging aims to overcome this limitation by recovering scene radiance across a wide range of intensities, with applications in photography, cinematography, automotive perception, and microscopy~\cite{hasinoff2016burst,froehlich2014creating,onzon2021neural, woo2022high}. Traditional HDR methods combine multiple exposures~\cite{debevec1997,kang2003high}, but motion between captures can cause misalignment and ghosting~\cite{tursun2015state}. Single-shot HDR imaging avoids inter-exposure alignment, making it attractive for dynamic scenes.

Existing single-shot HDR methods broadly follow two complementary directions. Measurement-driven approaches use coded-exposure sensors to capture multiple exposures within a single frame~\cite{nayar2000high,gu2010coded,kimura2018}. However, reconstructing HDR from these spatially incomplete measurements remains challenging: interpolation and hand-crafted priors {\em introduce artifacts and lose fine details}~\cite{gu2010coded, dai2025single}, whereas supervised reconstruction methods are typically trained for specific exposure configurations~\cite{kim2023joint,lee2026diffusion}. Alternatively, learning-based methods employ powerful learned priors to reconstruct HDR from a single low dynamic range (LDR) or RAW image~\cite{eilertsen2017hdr,zou2023rawhdr,wang2025lediff}. Although these methods can produce visually compelling results, their reliance on learned priors to recover information lost to saturation and noise can introduce hallucinated details that {\em deviate from the actual scene} (\cref{fig:teaser}a).

{\bf Can generative HDR stay grounded in reality?} We present \method, a single-shot HDR imaging framework that combines informative coded RAW measurements with a frozen pretrained diffusion prior through a physics-informed likelihood. Specifically, we use spatially multiplexed exposure (SME) to interleave long and short exposures within a single RAW frame, capturing complementary radiance information otherwise lost to clipping or noise in a single exposure. Our sensor-matched likelihood weights unsaturated readings by their inverse noise variance and treats saturated readings as lower bounds, guiding the diffusion prior toward reconstructions consistent with the captured measurements. 
By explicitly modeling the exposure pattern and ratio, \method supports different exposure configurations without retraining the prior.

We further extend \method to HDR video by integrating radiance along estimated optical-flow trajectories during long exposures. Our motion-aware forward model predicts motion-blurred long-exposure measurements, enabling sharp HDR reconstruction from one coded RAW frame per output frame, with an adjacent frame used only for motion estimation.

To enable comparisons across methods with different acquisition and input requirements, we synthesize method-specific measurements from shared HDR ground truth. Compared with the best single-exposure HDR image and LDR-to-HDR video methods, \method improves peak signal-to-noise ratio after perceptually uniform encoding (PSNR-PU) by \SI{11.0}{\decibel} and \SI{6.9}{\decibel}, respectively. It also outperforms coded-exposure reconstruction methods by more than \SI{3}{\decibel} for both images and videos. We also validate our approach on real captures and release $27$ coded RAW videos acquired using a Sony IMX378 sensor.

Our key contributions include:
\begin{itemize}
    \item An HDR reconstruction framework that combines coded RAW measurements with a pretrained diffusion prior through a physics-informed likelihood, without requiring retraining for different exposure configurations.

    \item A motion-aware reconstruction that models scene motion during long exposures to recover sharp HDR video from a single coded RAW frame per output frame.

    \item A publicly released dataset of $27$ real coded RAW videos, along with our reconstruction code and instructions for reproducing the acquisition pipeline using a low-cost, commercially available Raspberry Pi-compatible camera.
\end{itemize}

\section{Related Work}
\label{sec:related}

\parnobf{Multi-exposure HDR imaging and video}
Conventional HDR imaging captures images with different exposure durations, normalizes their responses to a common radiance scale, and merges complementary measurements~\cite{debevec1997}.
Subsequent methods improve reconstruction through noise-aware weighting and exposure optimization~\cite{granados2010,hasinoff2010}.
For HDR video, early methods align and merge frames captured with alternating exposures~\cite{kang2003high,kalantari2013patch}.
Learning-based approaches further improve motion estimation and alignment, enabling reconstruction under more complex scene motion~\cite{kalantari2019deep,chen2021hdr,xu2024hdrflow,guan2024diffusion}.
Nevertheless, capturing complementary exposures at different times can introduce misalignment and ghosting around motion and occlusions~\cite{tursun2015state}.
Multi-sensor systems avoid this temporal misalignment through simultaneous capture, but require additional optical hardware~\cite{tocci2011}.
We use a single coded frame from a commercial sensor, which needs no additional optics or frame alignment.

\parnobf{Single-shot HDR with spatially multiplexed exposures}
Spatial exposure multiplexing captures complementary exposures at different pixels of a single frame, using optical masks~\cite{nayar2000high}, coded electronic and rolling shutters~\cite{gu2010coded,cho2014single}, or programmable and commercial sensors~\cite{martel2020neural,kimura2018}.
Each exposure is spatially incomplete and full resolution HDR reconstruction is the challenge. 
Classical methods interpolate and merge the exposures~\cite{nayar2000high,gu2010coded}, use piecewise-linear estimation~\cite{aguerrebere2014iccp}, or impose sparse regularization~\cite{heide2014flexisp,serrano2016}; interpolation can alias and lose fine detail~\cite{gu2010coded}, and regularization can suppress fine structure.
Learned methods reconstruct interlaced and Quad-Bayer measurements~\cite{choi2017reconstructing,cogalan2020,jiang2021,kim2023joint,zhao2024}, exploit temporal information for video~\cite{cogalan2022learning,wang2023pix2hdr,ccougalan2023video}, or train a conditional diffusion model on three-exposure RAW~\cite{lee2026diffusion}.
Closest to our work, \citet{dai2025single} obtain spatially randomized exposures by combining a commercial sensor's global reset release shutter with a random fiber bundle and relay optics, and reconstruct with total-variation regularization, discarding saturated readings.
In contrast, we use the built-in SME mode of a commercial sensor, replace the hand-crafted prior with a pretrained diffusion prior that needs no training for the coding pattern, and keep saturated readings as lower bounds.

\parnobf{Single-exposure LDR-to-HDR reconstruction}
Rather than capturing complementary exposures, another direction estimates HDR radiance from a conventional single-exposure LDR or RAW image.
Early learning-based approaches use convolutional networks to expand LDR images into HDR radiance~\cite{eilertsen2017hdr,marnerides2018expandnet,liu2020singlehdr}, while \citet{zou2023rawhdr} reconstruct HDR directly from RAW measurements.
More recent generative approaches use diffusion priors to infer missing radiance and recover details in saturated regions~\cite{wang2025lediff,wu2026x2hdr,liu2026expocm,talegaonkar2026single}.
These approaches have also been extended to HDR video generation from LDR or SDR sequences~\cite{yu2026diffhdr,tedla2026generating}.
However, saturated highlights and noise-dominated shadows provide limited information about the underlying scene radiance.
Consequently, learned priors may generate visually plausible but hallucinated details that deviate from the captured scene.
We also use a diffusion prior, but constrain it with a coded frame that measures the bright regions and shadows a single exposure cannot.

\parnobf{Diffusion priors for inverse problems}
Pretrained diffusion models provide learned image priors that can be combined with measurement likelihoods to solve inverse problems at inference time.
Optimization-based formulations seek a maximum a posteriori (MAP) estimate~\cite{red-diff,gutha2025map,kim2026ddiff}, whereas posterior-sampling approaches draw reconstructions from the conditional distribution~\cite{chung2022diffusion,kawar2022denoising, cardoso2023,wu2024principled,zhang2025improving}.
For video inverse problems, image diffusion priors have been extended through temporally consistent sampling~\cite{kwon2025solving}, motion-aware guidance and propagation~\cite{daras2024warped,yeh2024diffir2vr}, and seed optimization~\cite{wang2026temporal}; other methods leverage pretrained video priors~\cite{spagnoletti2026lvtino,kwon2026avis,zhang2025step,bai2026instantvir}.
Related inverse solvers incorporate Poisson--Gaussian~\cite{li2025principled}, photon-limited~\cite{melidonis2025score}, or saturation-aware~\cite{shu2024deep} measurement models.
For HDR reconstruction, GDP~\cite{fei2023} combines multiple LDR exposures with a generative prior, while Bracket Diffusion~\cite{bemana2025bracket} generates consistent LDR exposure brackets.
In contrast, \method combines complementary coded RAW measurements with a pretrained diffusion prior through a physics-informed likelihood that accounts for noise and saturation.
This grounds the reconstruction in captured measurements, while the diffusion prior recovers missing structure.

\begin{figure*}[t]
  \centering
  \includegraphics[width=\textwidth]{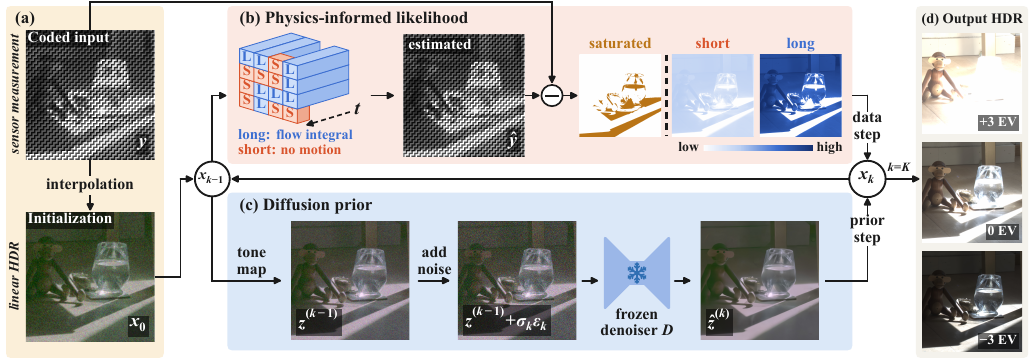}
  \caption{\textbf{Overview of \method.} (a) From a single coded measurement $y$, we obtain an initial linear HDR estimate $x_{0}$ by dividing each valid reading by its exposure and interpolating the rest. At each iteration, (b) the physics-informed likelihood predicts the coded measurement $\hat{y}$ from the current estimate, accounting for spatially varying exposures and motion, and compares it with $y$, weighting each reading by its inverse noise variance and treating saturated readings as lower bounds. (c) In the prior step, a pretrained diffusion model denoises the tone-mapped estimate. The data step then adjusts the output of the prior step to fit the coded measurement under this likelihood, and alternating the two steps progressively refines the linear HDR estimate. (d) After the last of the $K$ iterations, the final estimate gives the output HDR image, shown at three exposures.}
  \label{fig:method}
\end{figure*}

\section{Method}
\label{sec:method}

We recover linear HDR scene radiance from a single coded measurement containing spatially interleaved short and long exposures by combining a physics-informed likelihood with a pretrained RGB image diffusion prior (\cref{fig:method}). \Cref{sec:forward} describes the image formation model and \cref{sec:likelihood} derives a physics-informed likelihood. We then describe the diffusion solver (\cref{sec:prior}) and extend our framework to account for scene motion in HDR video (\cref{sec:video}).

\subsection{Image Formation Model}
\label{sec:forward}
\parnobf{Coded exposure}
A conventional camera captures a limited range of scene radiance in a single exposure, bounded by the sensor's additive noise $\sigma_r$ and full-well capacity $\mathrm{FW}$, both in the same units.
Changing the integration time shifts this measurable range without increasing the sensor's intrinsic dynamic range.
Coded-exposure sensors~\cite{nayar2000high,gu2010coded} extend this range by assigning different exposures to the photosites (physical sensor pixels) of a single RAW frame, here a long exposure $t_{l}$ and a short exposure $t_{s}$, capturing complementary ranges of scene radiance.
The resulting dynamic range (DR) combines the intrinsic sensor dynamic range with the gain from exposure coding:
\begin{equation}
  \mathrm{DR} =
  \underbrace{20 \log_{10} \big(\mathrm{FW} / \sigma_r\big)}_{\text{sensor dynamic range}}
  +
  \underbrace{20 \log_{10} \big(t_{l} / t_{s}\big)}_{\text{exposure-coding gain}}.
  \label{eq:dr}
\end{equation}
As \cref{eq:dr} shows, the coding gain depends only on the exposure ratio.
The Sony IMX378~\cite{sony2016imx378} records such a frame in its spatially multiplexed exposure (SME) mode, which arranges long- and short-exposure photosites in a fixed zig-zag pattern (\cref{fig:method}a; Supp.~Sec.~A).

\parnobf{Forward model}
We denote by $x$ the linear RGB radiance, normalized so that the long exposure saturates at $x = 1$. Values of $x$ above 1 are therefore valid and correspond to radiance that saturates the long exposure.
The RAW measurement $y_p$ at photosite $p$ is
\begin{equation}
  y_p = \mathcal{C}\big(a_p\, (\mathcal{B}x)_p + n_p\big),
  \label{eq:static}
\end{equation}
where $a_p$ denotes the relative exposure duration at photosite $p$, equal to $1$ for long-exposure photosites and $t_{s}/t_{l}$ for short-exposure photosites.
The operator $\mathcal{B}$ models Bayer color-filter sampling.
The noise-free predicted reading is $\hat{y}_p = a_p (\mathcal{B}x)_p$, and $\mathcal{C}(\cdot) = \mathrm{clip}(\cdot, 0, 1)$ models full-well saturation after normalization by the sensor's white level.
We model the sensor noise $n_p$ at photosite $p$ using the standard Poisson--Gaussian model~\cite{276126,foi2008practical}, accounting for photon shot noise and signal-independent additive noise (read and ADC noise).
Under a Gaussian approximation, the pre-clipping noise variance at photosite $p$ is $\sigma_p^2 = \kappa\, a_p (\mathcal{B}x)_p + \sigma_r^2$, where $\kappa$ is the normalized signal of one photoelectron, set by the sensor's conversion and analog gains. We calibrate $\kappa$ and the additive noise $\sigma_r$ for our camera (\cref{sec:exp_setup}) and assume independent noise across photosites. Together, noise and saturation bound the usable radiance range of each exposure: long-exposure photosites resolve darker regions, while short-exposure photosites extend the upper radiance limit by a factor of $t_{l}/t_{s}$.

\subsection{Physics-Informed Likelihood}
\label{sec:likelihood}

The information carried by a RAW measurement in \cref{eq:static} depends on its signal level.
A well-exposed reading, far above the noise floor and below the normalized clipping threshold $y_{\mathrm{c}}$ ($\sigma_r \ll y_p < y_{\mathrm{c}}$), provides a reliable estimate $y_p/a_p$ of $(\mathcal{B}x)_p$.
A reading near the noise floor, $y_p \approx \sigma_r$, provides a less reliable estimate.
In contrast, a saturated reading does not reveal the exact radiance but indicates that the underlying signal has reached the saturation threshold.
We therefore partition the photosites into the observed set $\mathcal{O} = \{p : y_p < y_{\mathrm{c}}\}$ and the saturated set $\mathcal{S} = \{p : y_p \geq y_{\mathrm{c}}\}$.

\parnobf{Inverse-variance weighting}
The radiance estimate $y_p/a_p$ of an unsaturated reading has noise variance $\sigma_p^2/a_p^2$, so, using the sensor noise model from \cref{sec:forward}, we weight the squared residual by the inverse variance:
\begin{equation}
  \ell_p = \frac{w_p}{2} \Big( (\mathcal{B}x)_p - \frac{y_p}{a_p} \Big)^2,
  \qquad
  w_p = \frac{a_p^2}{\sigma_p^2}.
  \label{eq:weight}
\end{equation}
The variance $\sigma_p^2$ depends on the unknown radiance, so we evaluate it at the current estimate of $x$ and hold it fixed while minimizing; with fixed weights, the log-variance term of the Gaussian likelihood is a constant and we omit it.
At the same scene radiance, an unsaturated long exposure provides a lower-variance radiance estimate than a short exposure and receives a higher weight.

\parnobf{Saturated readings as bounds}
A saturated reading provides a lower bound $b_p = y_{\mathrm{c}}/a_p$ on $(\mathcal{B}x)_p$, up to measurement noise.
Rather than treating the clipped value as an exact measurement, we impose a one-sided quadratic penalty as a surrogate for the censored-Gaussian likelihood:
\begin{equation}
  \ell_p^{\mathrm{sat}}
  = \frac{w_{\mathrm{b},p}}{2}
  \Big[\mathrm{ReLU}\big(b_p - (\mathcal{B}x)_p\big)\Big]^2,
  \label{eq:censor}
\end{equation}
where $w_{\mathrm{b},p}$ is the weight in \cref{eq:weight} evaluated at $b_p$.
The penalty in \cref{eq:censor} vanishes above the saturation bound, allowing the diffusion prior to determine the radiance magnitude, and retains information that methods such as \citet{dai2025single} discard.

Combining the inverse-variance-weighted residuals and the saturation penalties, we obtain the data term of the physics-informed likelihood:
\begin{equation}
  \mathcal{L}_{\mathrm{data}}(x)
  = \sum_{p \in \mathcal{O}} \ell_p
  + \sum_{p \in \mathcal{S}} \ell_p^{\mathrm{sat}}.
  \label{eq:likelihood}
\end{equation}

\subsection{Diffusion Solver}
\label{sec:prior}
The physics-informed likelihood constrains the reconstruction to match the coded measurement, while the diffusion prior helps recover information lost to noise, saturation, and incomplete sampling.
We combine these constraints using a pretrained unconditional image diffusion model~\cite{ADM}.

\parnobf{Objective}
We seek the linear radiance that balances measurement consistency and image plausibility:
\begin{equation}
  \min_{x}\; \mathcal{L}_{\mathrm{data}}(x) - \log p\big(\mathcal{T}(x)\big),
  \label{eq:objective}
\end{equation}
where $\mathcal{L}_{\mathrm{data}}$ is the negative log-likelihood of \cref{eq:likelihood}, evaluated in the linear domain through $(\mathcal{B}x)_p$, and $p$ is the diffusion prior, which acts on the tone-mapped image $z = \mathcal{T}(x)$.

\parnobf{Prior in the tone-mapped domain}
The diffusion prior was trained on ImageNet~\cite{deng2009imagenet} photographs, which are gamma-encoded and scaled to $[-1,1]$.
Linear HDR radiance spans several orders of magnitude and lies outside the distribution of images that the prior was trained on.
Before passing the radiance estimate to the prior, we compress it with the $\mu$-law transform $\mathcal{T}$~\cite{kalantari2017deep}, which maps radiance logarithmically onto $[-1,1]$.
This transform applies only to the prior, while the measurements and the data term stay in linear radiance.

\parnobf{Alternating solver}
As the prior is accessible only through its denoiser $D$, we follow DDS~\cite{chung2024decomposed} and approximate \cref{eq:objective} by alternating prior and data steps over decreasing noise levels $\sigma_1 > \dots > \sigma_K$ (\cref{sec:exp_ablation} compares other solvers):
\begin{align}
  \hat{z}^{(k)} &= D\big(z^{(k-1)} + \sigma_k \epsilon_k;\, \sigma_k\big), \label{eq:pstep} \\[2pt]
  x^{(k)} &= \arg\min_{x}\; \mathcal{L}_{\mathrm{data}}(x) + \tfrac{\beta_k}{2} \big\| \mathcal{T}(x) - \hat{z}^{(k)} \big\|^2, \label{eq:lstep}
\end{align}
where $z^{(k-1)} = \mathcal{T}(x^{(k-1)})$ and $\epsilon_k \sim \mathcal{N}(0, I)$.
The prior step (\cref{eq:pstep}) adds noise of level $\sigma_k$ to the current tone-mapped estimate and denoises it~\cite{efron2011tweedie}.
The data step (\cref{eq:lstep}) finds the radiance that fits the coded measurement while staying close to this denoised image, with weight $\beta_k = \beta\, \sigma_K / \sigma_k$; we solve it with a few Adam~\cite{kingma2014adam} steps starting from $\mathcal{T}^{-1}(\hat{z}^{(k)})$.
We initialize the RGB radiance $x_0$ by dividing each valid reading by its exposure and interpolating the rest.

\subsection{Motion-Aware Reconstruction}
\label{sec:video}

In dynamic scenes, the long exposure blurs moving objects, which the static forward model of \cref{sec:forward} cannot explain.
For each frame $n$, we reconstruct the radiance $x_n$ at time $\theta_n$, when both the long and the short exposure end.
We assume negligible motion during the short exposure, so short readings keep the static data term $\ell_p$.
\begin{figure}[t]
  \centering
  \includegraphics[width=0.95\linewidth]{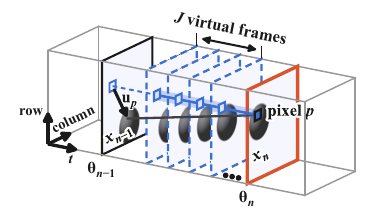}  
  \vspace{-2mm}
  \caption{\textbf{Motion-aware forward model.} Optical flow warps the reference HDR frame $x_n$ to $J$ virtual frames. The average of the virtual frames at photosite $p$ predicts the long reading.}
  \label{fig:motion}
  \vspace{-4mm}
\end{figure}

\parnobf{Motion-aware forward model}
We predict a long reading from $J$ virtual frames, which show $x_n$ at earlier times within the long exposure (\cref{fig:motion}).
Each such time lies $\delta\Delta$ before $\theta_n$, where $\Delta = \theta_n - \theta_{n-1}$ is the frame interval, so that the long exposure spans $\delta \in [0, d]$ with $d = t_{l} / \Delta$.
We estimate the backward optical flow $\mathbf{u}_p$, the displacement of the scene point at photosite $p$ from frame $n$ to frame $n-1$, with RAFT~\cite{teed2020raft}.
Under constant velocity, warping the whole frame $x_n$ back by $\delta$ times this flow gives the virtual frame $\mathcal{W}_{\delta} x_n$ at time $\theta_n - \delta\Delta$.
Averaging $J$ virtual frames at the midpoints $\delta_j = (j - \tfrac{1}{2})\, d / J$ of $J$ equal parts of $[0, d]$ predicts the long reading~\cite{hyun2015generalized}:
\begin{equation}
  \hat{y}_p = \frac{1}{J}\sum_{j=1}^{J} \big(\mathcal{B}\mathcal{W}_{\delta_j}x_n\big)_p,
  \label{eq:motion}
\end{equation}
replacing the static prediction of \cref{eq:static} for long readings.

\parnobf{Data term}
The data term of frame $n$ becomes
\begin{equation}
  \mathcal{L}_{\mathrm{data}}(x_n) = \sum_{p \in \mathcal{O}_{h}} \frac{(\hat{y}_p - y_p)^2}{2\tilde{\sigma}_p^2} + \sum_{p \in \mathcal{O}_{l}} \ell_p + \sum_{p \in \mathcal{S}} \ell_p^{\mathrm{sat}},
  \label{eq:video_objective}
\end{equation}
where $\mathcal{O}_{h}$ and $\mathcal{O}_{l}$ split the observed set $\mathcal{O}$ into long and short readings, and for saturated long readings the one-sided penalty of \cref{eq:censor} bounds $\hat{y}_p$ instead of $(\mathcal{B}x_n)_p$.
The variance $\tilde{\sigma}_p^2$ of a long reading accounts for both the sensor noise $\sigma_p^2$ of \cref{sec:forward} and the uncertainty of the motion prediction where the flow fails; Supp.~Sec.~E gives this motion-uncertainty term.
Following SVI~\cite{kwon2025solving}, consecutive frames share the noise $\epsilon_k$ of \cref{eq:pstep}, so the prior adds consistent details instead of flickering ones.

\section{Experiments}
\label{sec:experiments}

\Cref{sec:implementation} describes our implementation, and \cref{sec:exp_setup} the experimental setup, including our self-captured SME video dataset.
We compare our method with baselines on synthesized single frames (\cref{sec:exp_compare}) and videos (\cref{sec:exp_video}), then validate it on our captured dataset (\cref{sec:exp_hardware}).
The supplementary material gives all metrics (Supp.~Sec.~F), the noise calibration (Supp.~Sec.~D.2), and more image, video, and real-capture results (Supp.~Secs.~G--I).

\begin{figure*}[t]
  \centering
  \includegraphics[width=\textwidth,trim=0 0 1.44pt 0,clip]{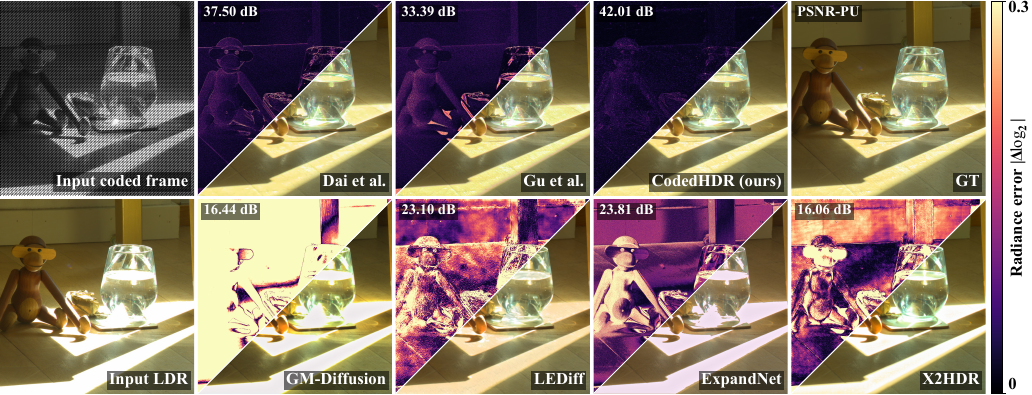}
  \caption{\textbf{Single-frame reconstruction on SI-HDR}. The methods in the top row take the coded frame as input, and those in the bottom row take a single LDR exposure. Each panel shows the reconstruction (lower right) and its radiance error (upper left).}
  \label{fig:qual_image}
\end{figure*}

\subsection{Implementation Details}
\label{sec:implementation}
Our method requires no training: the prior is a pretrained $256 \times 256$ ImageNet diffusion model~\cite{ADM}, and the solver runs $K = 64$ noise levels from $\sigma_1 = 1$ to $\sigma_K = 0.02$ with $\beta = 3000$ and $13$ Adam steps per data step. For video, $J$ in \cref{eq:motion} takes one sample per two pixels of the 99th-percentile motion during the long exposure. On one NVIDIA RTX 4090, the solver takes about $4$ minutes for a $3870 \times 3870$ coded SI-HDR frame and $24$ seconds for a $1920 \times 1056$ IMX378 video frame. Supp.~Sec.~E gives the remaining implementation details.

\subsection{Setup}
\label{sec:exp_setup}
\parnobf{Datasets}
For a fair comparison with ground truth, and to obtain coded frames with any coding pattern, we synthesize the inputs of all methods from reference HDR data (Supp.~Sec.~C).
For images, we use SI-HDR~\cite{hanji2022comparison}, $181$ scenes, each captured as five RAW exposures that we merge into the reference HDR image. For video, we render $10$ videos of moving scenes with ground-truth HDR. To validate our method on a real sensor, we capture $27$ coded RAW videos (Supp.~Sec.~D.1) with a Sony IMX378~\cite{sony2016imx378} in SME mode, which outputs only the coded RAW frames.
All captures use an exposure ratio $t_{l}/t_{s} \approx 64$: the long and short exposures are $32.3$ and $0.51$\,ms at $30$\,fps, and $16.2$ and $0.25$\,ms at $52$\,fps.
On this camera, we calibrate the noise model of \cref{sec:forward} as $\kappa = 9.94 \times 10^{-5}$ and $\sigma_r = 3.68 \times 10^{-4}$.

\parnobf{Metrics}
For images, following ExpoCM~\cite{liu2026expocm}, we report PSNR and SSIM after PU21~\cite{azimi2021pu21} encoding, PSNR after $\mu$-law tone mapping, LPIPS~\cite{zhang2018unreasonable}, and $\Delta E_{2000}$. PU21 maps the $99.9$th percentile of each reference to $4000$\,cd/m$^2$.
For video, following DiffHDR~\cite{yu2026diffhdr}, we report JOD from FovVideoVDP~\cite{mantiuk2021fovvideovdp} and the no-reference metrics DOVER~\cite{wu2023exploring}, MUSIQ~\cite{ke2021musiq}, and CLIPIQA~\cite{wang2023exploring} after a Reinhard tone map; we add PSNR-PU, LPIPS, and the log-radiance error in dark, mid-tone, and bright regions.

\begin{table}[t]
  \centering
  \caption{\textbf{Single-frame results on SI-HDR}. PU and $\mu$ denote metrics after PU21 encoding and $\mu$-law tone mapping. The best, second-best, and third-best results are shown in \textcolor{bestgreen}{\textbf{green}}, \textcolor{secondorange}{\textbf{orange}}, and \textcolor{thirdyellow}{\textbf{yellow}}, respectively.}
  \label{tab:image}
  \footnotesize
  \setlength{\tabcolsep}{3pt}
  \resizebox{\linewidth}{!}{%
  \begin{tabular}{llccccc}
    \toprule
    Method & Input & \begin{tabular}[c]{@{}c@{}}PSNR\\PU$\uparrow$\end{tabular} & \begin{tabular}[c]{@{}c@{}}SSIM\\PU$\uparrow$\end{tabular} & \begin{tabular}[c]{@{}c@{}}PSNR\\$\mu\uparrow$\end{tabular} & \begin{tabular}[c]{@{}c@{}}LPIPS\\$\downarrow$\end{tabular} & \begin{tabular}[c]{@{}c@{}}$\Delta E_{00}$\\$\downarrow$\end{tabular} \\
    \midrule
    \rowcolor[gray]{0.87}
    ExpandNet~\cite{marnerides2018expandnet} & sRGB LDR & 20.76 & 0.8835 & 27.84 & 0.2206 & 5.05 \\
    LEDiff~\cite{wang2025lediff} & sRGB LDR & 18.09 & 0.7263 & 25.26 & 0.3757 & 5.64 \\
    \rowcolor[gray]{0.87}
    X2HDR~\cite{wu2026x2hdr} & sRGB LDR & 16.28 & 0.7822 & 23.95 & 0.3802 & 6.42 \\
    GM-Diff~\cite{guan2025hdr} & sRGB LDR & 15.83 & 0.7882 & 22.33 & 0.3739 & 7.90 \\
    \rowcolor[gray]{0.87}
    RawHDR~\cite{zou2023rawhdr} & RAW LDR & 24.25 & \second{0.9222} & 31.94 & \third{0.1925} & 3.24 \\
    \citet{gu2010coded} & Coded (row) & \third{30.42} & 0.8834 & \third{37.18} & 0.2294 & \third{2.62} \\
    \rowcolor[gray]{0.87}
    \citet{dai2025single} & Coded (pixel) & \second{32.11} & \third{0.9116} & \second{38.74} & \second{0.1808} & \second{2.30} \\
    Ours & Coded (zig-zag) & \best{35.25} & \best{0.9472} & \best{42.01} & \best{0.1037} & \best{1.57} \\
    \bottomrule
  \end{tabular}}
\end{table}

\begin{table}[t]
  \centering
  \caption{\textbf{Video results on the rendered videos}. Dark, Mid, and Bright give the log-radiance error $|\Delta\log_2|$ in stops in these regions. The best, second-best, and third-best results are shown in \textcolor{bestgreen}{\textbf{green}}, \textcolor{secondorange}{\textbf{orange}}, and \textcolor{thirdyellow}{\textbf{yellow}}, respectively.}
  \label{tab:video}
  \footnotesize
  \setlength{\tabcolsep}{3pt}
  \resizebox{\linewidth}{!}{%
  \begin{tabular}{llcccccc}
    \toprule
    Method & Input & \begin{tabular}[c]{@{}c@{}}PSNR\\PU$\uparrow$\end{tabular} & \begin{tabular}[c]{@{}c@{}}JOD\\$\uparrow$\end{tabular} & \begin{tabular}[c]{@{}c@{}}LPIPS\\$\downarrow$\end{tabular} & \begin{tabular}[c]{@{}c@{}}Dark\\$\downarrow$\end{tabular} & \begin{tabular}[c]{@{}c@{}}Mid\\$\downarrow$\end{tabular} & \begin{tabular}[c]{@{}c@{}}Bright\\$\downarrow$\end{tabular} \\
    \midrule
    \rowcolor[gray]{0.87}
    DiffHDR~\cite{yu2026diffhdr} & LDR & 19.29 & 5.843 & 0.202 & 0.426 & 0.228 & 0.385 \\
    \rowcolor[gray]{1.0}
    \citet{tedla2026generating} & LDR & 20.04 & 5.849 & 0.203 & 0.427 & 0.229 & 0.361 \\
    \rowcolor[gray]{0.87}
    HDRFlow~\cite{xu2024hdrflow} & Alternating & \second{23.86} & \third{6.655} & \second{0.182} & \second{0.389} & \second{0.180} & \second{0.227} \\
    \rowcolor[gray]{1.0}
    \citet{choi2017reconstructing} & Coded (row) & \third{23.20} & \second{6.894} & 0.223 & 0.439 & 0.229 & \third{0.231} \\
    \rowcolor[gray]{0.87}
    \citet{dai2025single} & Coded (pixel) & 22.93 & 6.654 & \third{0.196} & \third{0.402} & \third{0.215} & 0.241 \\
    \rowcolor[gray]{1.0}
    \textbf{Ours} & Coded (zig-zag) & \best{26.95} & \best{7.937} & \best{0.119} & \best{0.216} & \best{0.123} & \best{0.115} \\
    \bottomrule
  \end{tabular}}
\end{table}

\begin{figure}[t]
  \centering
  \includegraphics[width=\linewidth]{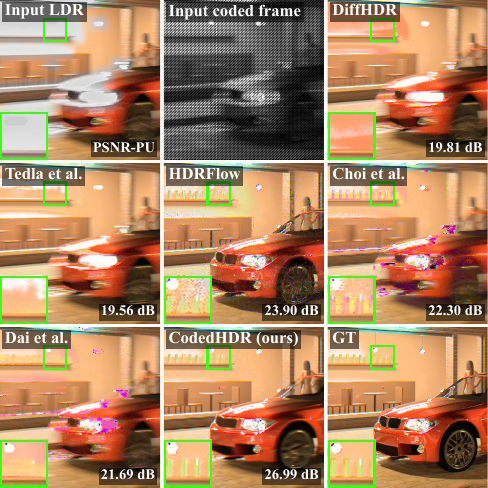}   \caption{\textbf{Video reconstruction}. A fast-motion frame; the inset shows a region clipped in the long exposure. Baselines blur or hallucinate it, HDRFlow adds noise, and ours recovers it cleanly.}
  \label{fig:video}
\end{figure}

\begin{figure*}[t]
  \centering
  \includegraphics[width=\textwidth]{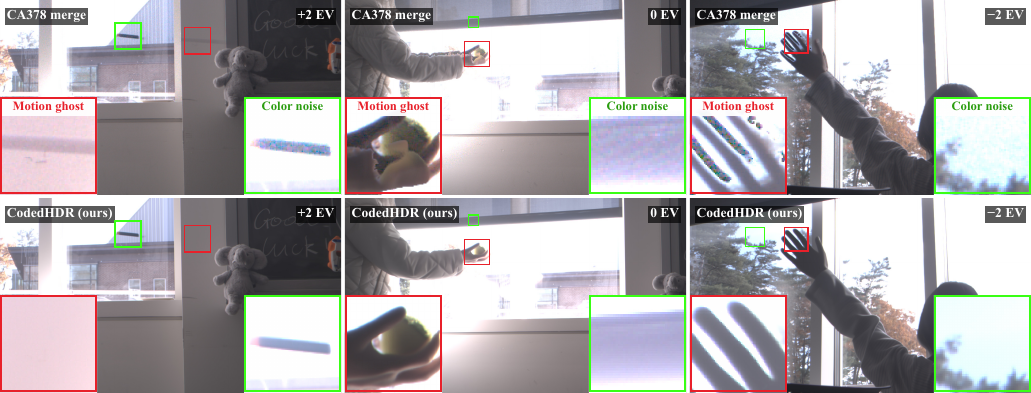}
    \caption{\textbf{Comparison with the CA378 merge} (real-captured). Three SME videos from a Sony IMX378~\cite{sony2016imx378}, each re-exposed to the marked EV. Top: CA378 merge~\cite{centuryarks2019ca378}; bottom: our method. The red and green insets enlarge the boxed regions.}
  \label{fig:compare_real}
\end{figure*}

\parnobf{Baselines}
For images, we compare two families of methods.
(a)~\emph{Single-exposure methods} receive one LDR frame: ExpandNet~\cite{marnerides2018expandnet}, LEDiff~\cite{wang2025lediff}, X2HDR~\cite{wu2026x2hdr}, and GM-Diffusion~\cite{guan2025hdr} take an sRGB image, and RawHDR~\cite{zou2023rawhdr} takes a RAW frame.
(b)~\emph{Coded-exposure methods} receive a frame with the coded pattern of their paper: \citet{gu2010coded} interpolate the two exposures of a row-pair pattern and merge them, and \citet{dai2025single} solve the inverse problem for a pixel-wise random pattern with a total-variation (TV) prior.
Our method uses the zig-zag pattern of SME.

For video, we compare three families.
(a)~\emph{LDR-to-HDR video methods}: DiffHDR~\cite{yu2026diffhdr} and \citet{tedla2026generating} convert an LDR video into HDR with a pretrained video diffusion model that fills in the clipped regions.
(b)~\emph{Coded-exposure video methods}: \citet{choi2017reconstructing} reconstruct HDR video from rows coded in ISO, and \citet{dai2025single} reconstruct each frame of a pixel-wise coded video independently.
Neither (a) nor (b) models the motion blur of a long exposure.
(c)~\emph{Multi-frame methods}: HDRFlow~\cite{xu2024hdrflow}, which we run with its released model, takes a video that alternates between full long and short frames and aligns and merges three such frames for every output frame, whereas our method uses one coded frame.

\subsection{Synthesized Single-Frame Results}
\label{sec:exp_compare}

\parnobf{Qualitative} \Cref{fig:qual_image} shows that our method clearly outperforms the LDR-input methods, which never measure the regions clipped in their single exposure, and reduces the errors that total variation and the interpolation of \citet{gu2010coded} leave along high-contrast edges.

\parnobf{Quantitative} As \cref{tab:image} shows, our method achieves the best score in every metric. It exceeds the best single-exposure method, RawHDR~\cite{zou2023rawhdr}, by $11.0$\,dB PSNR-PU and the best coded exposure method, \citet{dai2025single}, by $3.1$\,dB.
Measuring both exposures matters most: even the interpolation of \citet{gu2010coded} beats every single-exposure method by over $6$\,dB.
Over \citet{dai2025single}, we lower LPIPS by $43\%$; as the coding pattern changes our result by at most $0.37$\,dB (Supp.~Sec.~B), it comes from the prior and likelihood.

\subsection{Synthesized Video Results}
\label{sec:exp_video}
\parnobf{Qualitative} \Cref{fig:video} shows that our method preserves the structure of the highlights and reduces the noise in the shadows. The LDR-to-HDR video methods inherit the motion blur of the LDR long exposure and hallucinate its clipped highlights, such as the bright area in the green boxes. The coded-measurement methods of \citet{choi2017reconstructing} and \citet{dai2025single}, which do not model the motion during the long exposure, leave color artifacts on the moving car. HDRFlow, despite merging three full frames for every output frame, leaves visible noise on the wall and the car.

\parnobf{Quantitative} As \cref{tab:video} shows, our method achieves the best score in every metric. It exceeds the LDR-to-HDR video methods by at least $6.9$\,dB PSNR-PU and the coded-exposure video methods by at least $3.7$\,dB. Even HDRFlow, which merges three full long and short frames for every output frame, stays $3.1$\,dB behind.

\subsection{Real-Capture Results}
\label{sec:exp_hardware}
\parnobf{Baseline} We compare with the open-source HDR merge that the camera vendor releases for the IMX378 module CA378~\cite{centuryarks2019ca378}.
It splits the coded RAW frame into a long and a short exposure at full resolution, filling in the missing readings of each from neighbors, and merges the two.

\parnobf{Qualitative} \Cref{fig:compare_real} shows three scenes.
In all of them, the CA378 merge leaves motion ghosts of fast objects, such as a trail of the fast bullet on the wall, the doubled hand, and the broken fingers of a waving hand. It also produces color artifacts in the dark and bright regions.
Our method removes these ghosts and the color noise, and recovers sharper detail on the moving objects.

\parnobf{Quantitative} Real scenes lack ground truth, so we report the no-reference metrics of \cref{sec:exp_setup}. Over the CA378 merge, our method improves MUSIQ by $6.2$, DOVER by $0.11$, and CLIPIQA by $0.13$ (Supp.~Sec.~I).

\section{Ablation Study}
\label{sec:exp_ablation}

We ablate the design choices of \cref{sec:method} in order: the noise weighting of the likelihood, the handling of saturated readings, the diffusion solver, and the motion model.
Each ablation keeps the settings of \cref{sec:implementation} and changes only the variable under test. Supp.~Sec.~B further varies the coding pattern and the exposure ratio.

\begin{table}[t]
  \centering
  \caption{\textbf{Single-frame ablations on SI-HDR}. Each block changes one component of our method and keeps the rest: (a) the noise weights of the likelihood, (b) the treatment of saturated readings, and (c) the diffusion solver. The best, second-best, and third-best results are shown in \textcolor{bestgreen}{\textbf{green}}, \textcolor{secondorange}{\textbf{orange}}, and \textcolor{thirdyellow}{\textbf{yellow}}, respectively.}
  \label{tab:abl_image}
  \small
  \setlength{\tabcolsep}{3pt}
  \begin{tabular}{@{}lcccc@{}}
    \toprule
    Method & PSNR-PU\,$\uparrow$ & PSNR-$\mu$\,$\uparrow$ & LPIPS\,$\downarrow$ & $\Delta E_{2000}$\,$\downarrow$ \\
    \midrule
    \multicolumn{5}{@{}l}{\emph{(a) Likelihood weights}} \\
    \rowcolor[gray]{0.8}
    Unweighted & 21.98 & 27.05 & 0.709 & 8.56 \\
    \rowcolor[gray]{1.0}
    Uniform noise & 33.02 & 39.82 & \third{0.115} & 2.34 \\
    \midrule
    \multicolumn{5}{@{}l}{\emph{(b) Saturated readings}} \\
    \rowcolor[gray]{0.8}
    Clipped as data & 32.37 & 38.98 & 0.132 & 2.73 \\
    \rowcolor[gray]{1.0}
    Discarded & \third{34.56} & \third{41.23} & 0.124 & \second{1.59} \\
    \midrule
    \multicolumn{5}{@{}l}{\emph{(c) Diffusion solver}} \\
    \rowcolor[gray]{0.8}
    DDRM~\cite{kawar2022denoising} & 26.84 & 32.67 & 0.338 & 5.07 \\
    \rowcolor[gray]{1.0}
    MCGDiff~\cite{cardoso2023} & 26.07 & 32.34 & 0.269 & 3.42 \\
    \rowcolor[gray]{0.8}
    DAPS~\cite{zhang2025improving} & 34.44 & 40.87 & 0.155 & 1.72 \\
    \rowcolor[gray]{1.0}
    RED-Diff~\cite{red-diff} & \second{35.08} & \second{41.95} & \best{0.097} & \third{1.62} \\
    \midrule
    \rowcolor[gray]{0.8}
    Ours & \best{35.25} & \best{42.01} & \second{0.104} & \best{1.57} \\
    \bottomrule
  \end{tabular}
\end{table}

\setlength{\intextsep}{4pt}
\raggedbottom

\begin{table}[t]
  \centering
  \caption{\textbf{Motion model and prior ablation}. Averaged over the ten rendered videos. \emph{w/o motion model} keeps the diffusion prior; TV and TV + DRUNet keep the motion model. The best, second-best, and third-best results are shown in \textcolor{bestgreen}{\textbf{green}}, \textcolor{secondorange}{\textbf{orange}}, and \textcolor{thirdyellow}{\textbf{yellow}}, respectively.}
  \label{tab:abl_prior}
  \small
  \setlength{\tabcolsep}{3pt}
  \begin{tabular}{lcccc}
    \toprule
    Method & PSNR-PU\,$\uparrow$ & JOD\,$\uparrow$ & LPIPS\,$\downarrow$ & DOVER\,$\uparrow$ \\
    \midrule
    \rowcolor[gray]{0.8}
    w/o motion model & 24.82 & 7.109 & 0.209 & \second{0.458} \\
    \rowcolor[gray]{1.0}
    TV & \third{25.73} & \third{7.639} & \second{0.180} & 0.228 \\
    \rowcolor[gray]{0.8}
    TV + DRUNet~\cite{zhang2021plug} & \second{25.82} & \second{7.642} & \third{0.183} & \third{0.266} \\
    \rowcolor[gray]{1.0}
    Ours (diffusion) & \best{26.95} & \best{7.937} & \best{0.119} & \best{0.492} \\
    \bottomrule
  \end{tabular}
\end{table}

\begin{figure}[t]
  \centering
  \includegraphics[width=\linewidth]{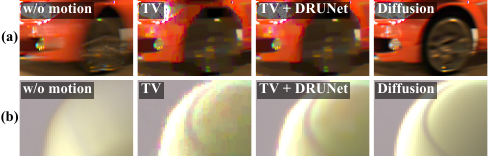}
  \caption{\textbf{Visual effect of the motion model and prior} ((a) synthesized, (b) real-captured). \emph{w/o motion} drops the motion model; the other panels keep it and change only the prior.}
  \label{fig:abl_motion}
\end{figure}

\parnobf{Likelihood weighting}
We weight each reading by its inverse noise variance (\cref{eq:weight}) and compare two alternatives (\cref{tab:abl_image}a): \emph{unweighted}, which trusts short and long readings equally, and \emph{uniform noise}, which ignores the signal dependence of the noise.
They cost $13.3$ and $2.2$\,dB PSNR-PU.

\parnobf{Saturation handling} Saturated readings carry lower-bound information on the radiance.
We use them as a lower bound (\cref{eq:censor}) and compare this with two alternatives (\cref{tab:abl_image}b): \emph{clipped as data}, which treats a saturated reading as a measurement at the clip level, and \emph{discarded}, which drops it.
Clipping biases the highlights toward the clip level and lowers PSNR-PU by $2.9$\,dB, and discarding loses the only constraint where both readings saturate and lowers PSNR-PU by $0.7$\,dB.

\parnobf{Choice of diffusion solver}
We compare DDS~\cite{chung2024decomposed} with RED-Diff~\cite{red-diff}, DAPS~\cite{zhang2025improving}, MCGDiff~\cite{cardoso2023}, and DDRM~\cite{kawar2022denoising} under the same prior and likelihood (\cref{tab:abl_image}c).
DAPS, MCGDiff, and DDRM return a random posterior sample, whose variance lowers the accuracy; DDS and RED-Diff return a deterministic estimate and score clearly higher.
DDS, which alternates a denoising step and a data step instead of optimizing both jointly as RED-Diff does, achieves the highest PSNR-PU and PSNR-$\mu$ and the lowest $\Delta E_{2000}$, while RED-Diff has a slightly lower LPIPS.

\parnobf{Motion model design}
Removing the motion model (\cref{eq:motion}) costs $2.1$\,dB PSNR-PU, and replacing the diffusion prior with TV or TV + DRUNet~\cite{zhang2021plug} costs $1.1$\,dB (\cref{tab:abl_prior}).
In \cref{fig:abl_motion}, the car wheel and the thrown ball blur without the motion model and show blocky artifacts and color noise with the simpler priors.

\section{Conclusion}
\label{sec:conclusion}

We presented \method, which combines a pretrained diffusion prior with a coded measurement to recover HDR images and video from a single coded RAW frame, and validated it on a real sensor, the Sony IMX378.
On images, it exceeds the best LDR-based baseline by more than $10$\,dB PSNR-PU and the best coded-exposure baseline by $3$\,dB.
With its motion model, it also reconstructs HDR video, exceeding the LDR-input video methods by more than $6$\,dB and the best coded-exposure baseline by nearly $4$\,dB.
A key limitation is the reconstruction time, up to minutes per frame, which distilling the prior into a few-step model could reduce.
More broadly, we hope this work encourages pairing better measurements with stronger priors for other imaging problems whose measurements can be designed.

\section*{Acknowledgments}
This work was supported in part by the NSF Grant No. CCF-2403122. The authors thank Dhawal Sirikonda and Nevindu M. Batagoda for assistance with paper writing, and Feng Hong for assistance with data collection.

\section*{LLM Usage Statement}
We used Claude to assist with code development, figure preparation, and language editing for clarity. All research ideas and methods were developed by the authors, and all experiments and results were conducted and verified by the authors, who take full responsibility for the content of this manuscript.
{
    \small
    \bibliographystyle{ieeenat_fullname}
    \bibliography{main}
}

\clearpage
\onecolumn
\setcounter{page}{1}
\pagestyle{plain}

\appendix
\counterwithin{figure}{section}
\counterwithin{table}{section}
\counterwithin{equation}{section}
\renewcommand{\thefigure}{\thesection\arabic{figure}}
\renewcommand{\thetable}{\thesection\arabic{table}}
\renewcommand{\theequation}{\thesection\arabic{equation}}
\setcounter{tocdepth}{2}
\setcounter{secnumdepth}{3}

\begin{center}
  {\Large\bf \thetitle} \\[0.3em]
  {\Large\bf Supplementary Material}
\end{center}

\vspace{2em}

\addtocontents{toc}{\protect\setcounter{tocdepth}{2}}
\tableofcontents

\clearpage

\section{SME mode of the IMX378}
\label{sec:supp_sme_mode}

\begin{figure}[t]
  \centering
  \includegraphics[width=0.6\linewidth]{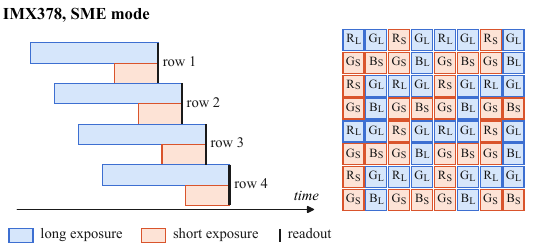}
  \caption{\textbf{SME mode of the Sony IMX378.} Left: long photosites integrate for $t_{l}$ and short ones for $t_{s}$, and both are read out together. Right: $8 \times 8$ photosites of long (L) and short (S) exposure; the pattern repeats every $4 \times 4$ photosites.}
  \label{fig:supp_sme_timing}
\end{figure}

In its spatially multiplexed exposure (SME) mode, the Sony IMX378 exposes each photosite of a RAW frame for a long or a short time, $t_{l}$ or $t_{s}$, in the zig-zag pattern of \cref{fig:supp_sme_timing} (right), in which every $2 \times 2$ cell has two long and two short photosites, and outputs every reading unmerged (\cref{sec:forward,sec:exp_setup}).
Both exposures of a row end at its readout, so the short exposure covers the last $t_{s}$ of the long one (\cref{fig:supp_sme_timing}, left).
We enable the mode by writing \texttt{0x21} to register \texttt{0x0220}, and set $t_{l}$ and $t_{s}$, in lines, in registers \texttt{0x0202} and \texttt{0x0224} (\cref{tab:supp_capture}).

\section{Coding pattern, exposure ratio, bit depth, and hyperparameters}
\label{sec:supp_ratio}

Our method is not tied to a single coding pattern or exposure ratio $\rho = t_{l}/t_{s}$, so we can change them without changing the solver or training a model.
Shading in \cref{tab:abl_code,tab:abl_ratio} marks the setting of the main paper.

\parnobf{Coding pattern}
We test five patterns with unchanged settings: the zig-zag pattern of SME, the row pairs of~\citet{gu2010coded}, the pixel-wise random pattern of~\citet{dai2025single}, and the zig-zag and row-pair patterns at twice the period: the zig-zag pattern then repeats every $8 \times 8$ photosites instead of every $4 \times 4$, and the row-pair pattern alternates four long and four short rows instead of two and two.
Every pattern is within $0.37$\,dB PSNR-PU of the zig-zag pattern (\cref{tab:abl_code}).
The random pattern scores best, but \citet{dai2025single} need a fiber bundle and relay optics in front of the sensor to produce it, whereas the zig-zag pattern comes with a commercial sensor.
Because the patterns differ so little, our $3.1$\,dB gain over~\citet{dai2025single} in \cref{tab:image} comes from the reconstruction, not from the pattern.
\begin{table}[t]
  \centering
  \caption{\textbf{Coding pattern} (synthesized). We evaluate different coding patterns on $160$ scenes from the SI-HDR~\cite{hanji2022comparison} dataset. The results show \method is independent of the coding pattern.}
  \label{tab:abl_code}
  \small
  \begin{tabular}{@{}lccc@{}}
    \toprule
    Coding pattern & PSNR-PU\,$\uparrow$ & SSIM-PU\,$\uparrow$ & LPIPS\,$\downarrow$ \\
    \midrule
    \rowcolor[gray]{0.9} Zig-zag (SME) & 35.25 & 0.9472 & 0.104 \\
    Zig-zag, $2\times$ period & 35.22 & 0.9469 & 0.104 \\
    Row-pair~\cite{gu2010coded} & 35.35 & 0.9403 & 0.105 \\
    Row-pair, $2\times$ period & 35.15 & 0.9397 & 0.102 \\
    Pixel-wise random~\cite{dai2025single} & 35.62 & 0.9472 & 0.096 \\
    \bottomrule
  \end{tabular}
\end{table}
\parnobf{Exposure ratio}
We also ablate the exposure ratio: we keep the long exposure at $32.3$\,ms and shorten the short exposure, so that $\rho$ ranges from $16$ to $512$.
On images (\cref{tab:abl_ratio}, top), PSNR-PU rises from $35.73$\,dB at $\rho = 16$ to $36.94$\,dB at $\rho = 256$ and stays near this value at $\rho = 512$: a larger ratio recovers highlights that saturate both exposures, but the shorter short exposure collects fewer photons, so its readings are noisier and LPIPS rises slightly, from $0.085$ to $0.102$.
The video of \cref{fig:video} (\cref{tab:abl_ratio}, bottom) prefers a smaller ratio, with the best PSNR-PU and JOD at $\rho = 64$ and the lowest LPIPS at $\rho = 16$, because its moving regions rely on the short readings, whose noise grows with $\rho$.
Overall, the differences are small: over this $32\times$ range of $\rho$, PSNR-PU varies by at most $1.2$\,dB on images and $0.9$\,dB on video with unchanged settings, so our method carries over to other exposure ratios without retuning.
\parnobf{Hyperparameters}
On the images of the exposure-ratio test, $21$ scenes chosen once and kept fixed, we change one solver setting at a time (\cref{tab:abl_hp}): the data-step weight $\beta$ (\cref{eq:lstep}), which controls how close the data step stays to the estimate of the prior; the number of levels $K$; and the number of Adam steps per data step.
The result barely depends on $K$ (at most $0.08$\,dB PSNR-PU between $16$ and $128$) or on the number of Adam steps between $8$ and $26$ ($0.19$\,dB).
Halving or doubling $\beta$ changes PSNR-PU by at most $0.36$\,dB; only $\beta = 750$ and $4$ Adam steps lose more than $1$\,dB.
With a smaller $\beta$, the data step moves further from the estimate of the prior and fits the noise of the short readings, so $\beta = 1500$ lowers PSNR-PU; with a larger $\beta$, it stays too close to that estimate, so $\beta = 6000$ keeps PSNR-PU but worsens LPIPS and JOD.
Doubling the Adam steps to $26$ improves PSNR-PU, LPIPS, and JOD slightly, but it also doubles the work of every data step; we keep $13$ steps as a trade-off between this small gain and run time.
\parnobf{Bit depth}
On the same $21$ scenes and with unchanged settings, we quantize the simulated coded RAW at $8$, $10$, or $12$ bits (\cref{tab:abl_bits}).
Going from $8$ to $10$ bits raises PSNR-PU by $0.25$ to $0.70$\,dB for every method, and $12$ bits adds at most $0.37$\,dB; ours leads at every bit depth, by at least $3.7$\,dB.
\begin{table}[t]
  \centering
  \caption{\textbf{Exposure ratio} (synthesized). Top: images, with JOD from FovVideoVDP~\cite{mantiuk2021fovvideovdp} on the still image. Bottom: the rendered video of \cref{fig:video}.}
  \label{tab:abl_ratio}
  \footnotesize
  \setlength{\tabcolsep}{2.5pt}
  \begin{tabular*}{\linewidth}{@{\extracolsep{\fill}}lcccccc@{}}
    \toprule
    $\rho$ & 16 & 32 & \cellcolor[gray]{0.9}64 & 128 & 256 & 512 \\
    \midrule
    \multicolumn{7}{@{}l}{\emph{Images}} \\
    $t_{s}$ (ms) & 2.02 & 1.01 & \cellcolor[gray]{0.9}0.505 & 0.252 & 0.126 & 0.063 \\
    PSNR-PU\,$\uparrow$ & 35.73 & 36.28 & \cellcolor[gray]{0.9}36.53 & 36.64 & 36.94 & 36.89 \\
    LPIPS\,$\downarrow$ & 0.085 & 0.087 & \cellcolor[gray]{0.9}0.089 & 0.092 & 0.097 & 0.102 \\
    JOD\,$\uparrow$ & 9.240 & 9.326 & \cellcolor[gray]{0.9}9.372 & 9.411 & 9.426 & 9.410 \\
    \midrule
    \multicolumn{7}{@{}l}{\emph{Video}} \\
    PSNR-PU\,$\uparrow$ & 26.36 & 26.88 & \cellcolor[gray]{0.9}26.99 & 26.75 & 26.41 & 26.10 \\
    LPIPS\,$\downarrow$ & 0.102 & 0.134 & \cellcolor[gray]{0.9}0.167 & 0.192 & 0.210 & 0.220 \\
    JOD\,$\uparrow$ & 6.503 & 7.154 & \cellcolor[gray]{0.9}7.345 & 7.296 & 7.173 & 7.057 \\
    \bottomrule
  \end{tabular*}
\end{table}
\begin{table}[t]
  \centering
  \caption{\textbf{Hyperparameters of the solver} (synthesized). Zig-zag pattern; one setting changes at a time, and the others stay at those of the main paper (shaded).}
  \label{tab:abl_hp}
  \footnotesize
  \setlength{\tabcolsep}{3pt}
  \begin{tabular*}{\linewidth}{@{\extracolsep{\fill}}llccc@{}}
    \toprule
    & Value & PSNR-PU\,$\uparrow$ & LPIPS\,$\downarrow$ & JOD\,$\uparrow$ \\
    \midrule
    \multirow{5}{*}{$\beta$} & 750 & 34.97 & 0.163 & 9.363 \\
    & 1500 & 36.17 & 0.096 & 9.373 \\
    & \cellcolor[gray]{0.9}3000 & \cellcolor[gray]{0.9}36.53 & \cellcolor[gray]{0.9}0.089 & \cellcolor[gray]{0.9}9.372 \\
    & 6000 & 36.56 & 0.102 & 9.358 \\
    & 12000 & 36.26 & 0.124 & 9.311 \\
    \midrule
    \multirow{4}{*}{$K$} & 16 & 36.45 & 0.092 & 9.367 \\
    & 32 & 36.51 & 0.090 & 9.369 \\
    & \cellcolor[gray]{0.9}64 & \cellcolor[gray]{0.9}36.53 & \cellcolor[gray]{0.9}0.089 & \cellcolor[gray]{0.9}9.372 \\
    & 128 & 36.51 & 0.089 & 9.375 \\
    \midrule
    \multirow{4}{*}{Adam steps} & 4 & 35.36 & 0.123 & 9.364 \\
    & 8 & 36.37 & 0.086 & 9.366 \\
    & \cellcolor[gray]{0.9}13 & \cellcolor[gray]{0.9}36.53 & \cellcolor[gray]{0.9}0.089 & \cellcolor[gray]{0.9}9.372 \\
    & 26 & 36.56 & 0.085 & 9.381 \\
    \bottomrule
  \end{tabular*}
\end{table}
\begin{table}[t]
  \centering
  \caption{\textbf{Bit depth of the coded RAW} (synthesized). PSNR-PU on the $21$ scenes of \cref{tab:abl_hp}.}
  \label{tab:abl_bits}
  \footnotesize
  \begin{tabular*}{\linewidth}{@{\extracolsep{\fill}}lccc@{}}
    \toprule
    Method & 8 bits & 10 bits & 12 bits \\
    \midrule
    RawHDR~\cite{zou2023rawhdr} & 24.47 & 24.72 & 25.09 \\
    \citet{gu2010coded} & 30.27 & 30.74 & 30.82 \\
    \citet{dai2025single} & 32.48 & 33.18 & 33.23 \\
    \method & 36.53 & 36.92 & 36.94 \\
    \bottomrule
  \end{tabular*}
\end{table}

\section{Data synthesis details}
\label{sec:supp_sim}
\subsection{SI-HDR images}
\label{sec:supp_sim_img}
For each of its $181$ scenes, SI-HDR~\cite{hanji2022comparison} provides five RAW exposures $3$\,EV apart and a merged HDR image.
The merged image is demosaiced, but to synthesize one reading per photosite we need the radiance at every photosite of the Bayer mosaic, so we merge the RAW exposures ourselves.
We subtract the black level, divide by the white level, and estimate the ratio between adjacent exposures from photosites well exposed in both.
We then average the five exposures of each photosite with the triangle weight of \citet{debevec1997}, ignoring readings within $0.02$ of the black or white level, and keep the central $3870 \times 3870$ photosites.
We scale each reference so that the median long reading is $0.25$, while at most $15\%$ of the long and $0.5\%$ of the short readings saturate ($12\%$ and $0.1\%$ on average).
We then synthesize the long and short exposures ($\rho = 64$) with Poisson--Gaussian noise, quantize them to $8$ bits, and keep at each photosite the exposure that the zig-zag pattern assigns to it.
The single-exposure baselines receive the long frame, as sRGB or, for RawHDR, as RAW; \citet{gu2010coded} receive row pairs, and \citet{dai2025single} a pixel-wise random pattern.

\subsection{Rendered videos}
\label{sec:supp_sim_video}
We render $10$ videos in Blender Cycles~\cite{blender}, each with $30$ frames at $60$\,fps and $1920 \times 1056$ pixels.
They show five scenes: a classroom, a living room with a bright window, a candle-lit room, a stage with a neon sign, and a night street with a passing car.
Each scene has a slow and a fast camera pan, of $5$ and $20$ pixels per frame, and people or cars move within it.
The references span $14$ to $19.5$ stops between the $0.1$st and $99.9$th percentiles of luminance.

To capture motion within the long exposure, we render $24$ sub-frames per frame ($1440$ per second) at $512$ samples per pixel.
At the end of each frame, we also render a nearly noise-free reference at $8192$ or $16384$ samples per pixel.
We convert all renders from linear Rec.\,709 to camera RGB with a camera color matrix.
The long exposure lasts the whole frame, $1/60$\,s, so the long readings average its $24$ sub-frames.
The short exposure ends with the long one and is $64$ times shorter, $1/3840$\,s, which is less than one sub-frame; the short readings therefore use the reference at the end of the frame, scaled by $1/64$.
We scale the radiance with the rule of \cref{sec:supp_sim_img} as if the long exposure lasted $1/15$\,s; at the actual $1/60$\,s, $2$ to $5\%$ of the long readings saturate.

The video baselines receive different inputs: the LDR-to-HDR methods receive the long frames, HDRFlow~\cite{xu2024hdrflow} frames that alternate between the long and short exposure, \citet{choi2017reconstructing} frames whose rows alternate between two ISO settings, and \citet{dai2025single} pixel-wise coded frames.

\section{SME video dataset and noise calibration}
\label{sec:supp_sme}
\subsection{Video capture}
\begin{figure}[t]
  \centering
  \includegraphics[width=0.55\linewidth]{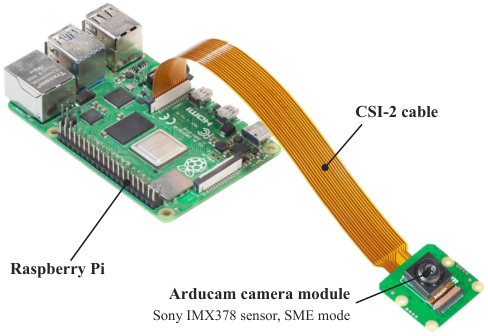}
  \caption{\textbf{Capture hardware.} Product photograph of the Arducam IMX378 module on a Raspberry Pi~4; our setup connects the same module to a Raspberry Pi~5.}
  \label{fig:supp_rig}
\end{figure}

\begin{figure}[t]
  \centering
  \includegraphics[width=0.75\linewidth]{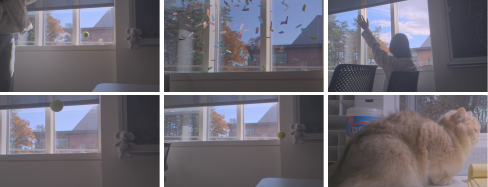}
  \caption{\textbf{SME videos} (real-captured). One frame of the \method\ reconstruction of six of our $27$ videos.}
  \label{fig:sme_dataset}
\end{figure}

We captured $27$ real videos with an Arducam IMX378 module connected to a Raspberry Pi 5 (\cref{fig:supp_rig,fig:sme_dataset}).
We read the unmerged coded RAW stream directly, at $30$\,fps ($8$ videos) or $52$\,fps ($19$ videos), with $\rho = 64$ and analog gain $1$ (\cref{tab:supp_capture}).
The CA378 merge (\cref{sec:exp_hardware}) is software from CenturyArks, which sells another IMX378 module; since our module has the same sensor and SME output, we apply the merge to our RAW frames unchanged.
\begin{table}[t]
  \centering
  \caption{\textbf{Capture settings of the SME videos} (real-captured).}
  \label{tab:supp_capture}
  \footnotesize
  \begin{tabular}{@{}lll@{}}
    \toprule
    & $30$\,fps & $52$\,fps \\
    \midrule
    Long / short exposure & $32.3$ / $0.51$\,ms & $16.2$ / $0.25$\,ms \\
    Long / short lines & $3712$ / $58$ & $1856$ / $29$ \\
    Line time & $8.71$\,$\mu$s & $8.71$\,$\mu$s \\
    Frames per video & $100$ & $156$ \\
    Black / white level (DN) & $257$ / $4095$ & $257$ / $4095$ \\
    \bottomrule
  \end{tabular}
\end{table}

\begin{table*}[t]
  \centering
  \caption{\textbf{Single-frame results with all metrics} (synthesized). \Cref{tab:image} of the main paper with all metrics, over the $181$ SI-HDR scenes. `-PU', `-$\mu$', and `-$l$' denote metrics in the PU21, $\mu$-law, and linear domains. The best, second-best, and third-best results are shown in \textcolor{bestgreen}{\textbf{green}}, \textcolor{secondorange}{\textbf{orange}}, and \textcolor{thirdyellow}{\textbf{yellow}}, respectively.}
  \label{tab:supp_image_full}
  \small
  \setlength{\tabcolsep}{3.2pt}
  \resizebox{0.95\textwidth}{!}{%
  \begin{tabular}{llcccccccc}
    \toprule
    Method & Input & PSNR-PU\,$\uparrow$ & SSIM-PU\,$\uparrow$ & PSNR-$\mu$\,$\uparrow$ & SSIM-$\mu$\,$\uparrow$ & PSNR-$l$\,$\uparrow$ & MS-SSIM-$\mu$\,$\uparrow$ & LPIPS\,$\downarrow$ & $\Delta E_{2000}$\,$\downarrow$ \\
    \midrule
    \rowcolor[gray]{0.85}
    ExpandNet~\cite{marnerides2018expandnet} & sRGB LDR & 20.76 & 0.8835 & 27.84 & 0.9376 & 24.28 & 0.9601 & 0.2206 & 5.05 \\
    LEDiff~\cite{wang2025lediff} & sRGB LDR & 18.09 & 0.7263 & 25.26 & 0.8367 & 21.63 & 0.8895 & 0.3757 & 5.64 \\
    \rowcolor[gray]{0.85}
    X2HDR~\cite{wu2026x2hdr} & sRGB LDR & 16.28 & 0.7822 & 23.95 & 0.8685 & 18.82 & 0.9197 & 0.3802 & 6.42 \\
    GM-Diff~\cite{guan2025hdr} & sRGB LDR & 15.83 & 0.7882 & 22.33 & 0.8654 & 22.33 & 0.9216 & 0.3739 & 7.90 \\
    \rowcolor[gray]{0.85}
    RawHDR~\cite{zou2023rawhdr} & RAW LDR & 24.25 & \second{0.9222} & 31.94 & \second{0.9585} & 25.99 & 0.9776 & \third{0.1925} & 3.24 \\
    \citet{gu2010coded} & Coded (row) & \third{30.42} & 0.8834 & \third{37.18} & 0.9413 & \third{33.84} & \third{0.9872} & 0.2294 & \third{2.62} \\
    \rowcolor[gray]{0.85}
    \citet{dai2025single} & Coded (pixel) & \second{32.11} & \third{0.9116} & \second{38.74} & \third{0.9546} & \second{37.76} & \second{0.9890} & \second{0.1808} & \second{2.30} \\
    Ours & Coded (zig-zag) & \best{35.25} & \best{0.9472} & \best{42.01} & \best{0.9739} & \best{40.76} & \best{0.9943} & \best{0.1037} & \best{1.57} \\
    \bottomrule
  \end{tabular}}
\end{table*}
\subsection{Noise calibration}
The likelihood needs two noise parameters (\cref{sec:forward}): $\kappa$, the normalized reading produced by one photoelectron, and $\sigma_r$, the standard deviation of the normalized read noise.
\parnobf{Noise model}
A photosite that collects $n$ photoelectrons, with $n$ Poisson distributed, gives the raw reading $v = v_{\mathrm{b}} + n/g + e$, where $v_{\mathrm{b}}$ is the black level, $g$ the conversion gain in electrons per DN, and $e$ the read noise, whose standard deviation is $\sigma_e$ electrons, or $\sigma_e/g$ DN.
We normalize each reading as $y = (v - v_{\mathrm{b}})/(v_{\mathrm{w}} - v_{\mathrm{b}})$, where the white level $v_{\mathrm{w}} = 4095$\,DN is the largest $12$-bit code, so that $y = 1$ at saturation.
The normalized reading then has variance $\kappa\,\mathbb{E}[y] + \sigma_r^2$, with
\begin{equation}
  \kappa = \frac{1}{g\,(v_{\mathrm{w}} - v_{\mathrm{b}})}, \qquad \sigma_r = \kappa\, \sigma_e.
  \label{eq:supp_cal}
\end{equation}
The variance thus grows linearly with the mean, with slope $\kappa$.
We measure all values at our capture settings.
\parnobf{Step 1: black level and read noise}
With the lens capped, no light reaches the sensor, so every reading is $v_{\mathrm{b}} + e$.
We record four bursts of $16$ dark frames.
The mean of the readings is the black level, $v_{\mathrm{b}} = 257$\,DN, which we use for both exposures, and their standard deviation over time is the read noise, $1.41$\,DN.
\parnobf{Step 2: $\kappa$}
We record bursts of $8$ SME frames of a static, lit scene, normalize them with $v_{\mathrm{b}}$ and $v_{\mathrm{w}}$, and compute the mean and variance of every photosite over the $8$ frames.
A variance from $8$ samples is noisy, so we group photosites with similar means and average their variances.
For means between $0.001$ and $0.54$, the averaged variances lie within $5\%$ of a straight line, as \cref{eq:supp_cal} predicts.
Its slope is $9.98 \times 10^{-5}$ for long and $9.90 \times 10^{-5}$ for short photosites; the two agree within $1\%$ because both exposures pass through the same readout circuit.
We use their mean, $\kappa = 9.94 \times 10^{-5}$.
\parnobf{Step 3: $\sigma_r$}
Solving \cref{eq:supp_cal} for the conversion gain gives $g = 1/(\kappa\,(v_{\mathrm{w}} - v_{\mathrm{b}})) = 2.62$\,e$^-$/DN.
The read noise of Step 1 is then $\sigma_e = 1.41\,\mathrm{DN} \times 2.62$\,e$^-$/DN $= 3.7$\,e$^-$, and $\sigma_r = \kappa\,\sigma_e = 3.68 \times 10^{-4}$.
We use these values of $\kappa$ and $\sigma_r$ for every real capture.
The likelihood ignores row noise, an offset shared by all photosites of a row, because it is only $0.19$\,e$^-$.

\section{Implementation details}
\label{sec:supp_impl}
\begin{figure}[t]
  \centering
  \includegraphics[width=0.8\linewidth]{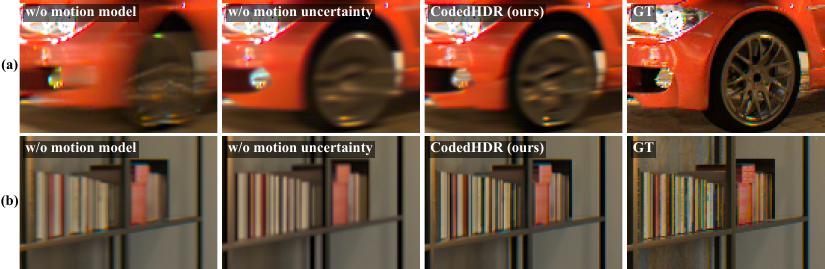}
  \caption{\textbf{Without the motion model and without the motion-uncertainty term} (synthesized). From left: without the motion model of \cref{eq:motion}, without the term of \cref{eq:flowvar}, ours, and ground truth, for (a) the car wheel of \cref{fig:video} and (b) a bookshelf during a camera pan.}
  \label{fig:supp_nu}
\end{figure}

\parnobf{Motion uncertainty}
Near motion boundaries and occlusions, optical flow is unreliable and the motion-aware prediction of a long reading is wrong, so we add the resulting error to the variance of that reading in \cref{eq:video_objective}:
\begin{equation}
  \tilde{\sigma}_p^2 = \underbrace{\sigma_p^2}_{\makebox[0pt]{\scriptsize sensor noise}} + \underbrace{\Big( \xi_p\, \tfrac{d}{2}\, \sigma_{\mathbf{u}}\, \big\|\nabla \hat{y}_p\big\| \Big)^2}_{\text{motion uncertainty}},
  \label{eq:flowvar}
\end{equation}
with $\sigma_p^2 = \kappa\, \hat{y}_p + \sigma_r^2$.
A flow error of $\sigma_{\mathbf{u}}$ pixels shifts the samples of \cref{eq:motion} by $\tfrac{d}{2}\sigma_{\mathbf{u}}$ on average, and the resulting error of the prediction grows with the gradient $\|\nabla \hat{y}_p\|$.
The factor $\xi_p = R_p / (R_p + \tau^2)$, with $\tau = 5$ and $R_p$ the noise-normalized squared residual of the long readings in the Bayer cell of $p$, turns the term on only where these readings disagree with the prediction (\cref{fig:supp_nu}).
Long readings that still disagree with the prediction are excluded from \cref{eq:video_objective}, together with their bounds.
A Bayer cell is excluded when its $R_p$, or the mean $R_p$ over its $5 \times 5$ neighborhood, exceeds $\tau_k^2$.
The threshold $\tau_k$ falls geometrically from $50$ to $\tau$ over the levels, but equals $\tau$ from the start where the nearby short readings already contradict the long ones.
In this test and in $\xi_p$, the variance in $R_p$ uses the term of \cref{eq:flowvar} with a flow error of $2$ pixels instead of $\sigma_{\mathbf{u}}$, the larger of the gradients of the prediction and of the observed long readings, and only on moving cells; $R_p$ is updated after every Adam step.
Long readings whose $J$ samples leave the frame are excluded too.

\parnobf{Demosaicing}
We have no separate demosaicing stage.
For each $2 \times 2$ Bayer cell, $x$ holds one red, one green, and one blue radiance, so it has the same samples as a RAW frame, except that the two greens share one value.
For each photosite, the operator $\mathcal{B}$ in the likelihood selects the color that its filter passes, so every reading is compared with the color it measured, and the same optimization undoes both the color sampling and the exposure coding.
Our output is therefore a linear HDR RAW frame at the sensor resolution; as for any RAW frame, demosaicing to full-resolution RGB comes afterwards, and only for display and for LPIPS and JOD, where the estimate and the reference pass through the same fixed pipeline of white balance, demosaicing, and color matrix.
No hand-crafted demosaicing assumption, such as smooth color differences, enters the reconstruction; where a color of a cell is saturated or too noisy, the prior fills it in from the context.
The shared green is the one simplification: a demosaicer cannot use a difference between the two greens of a cell, so green detail finer than one cell is not recovered.
\parnobf{Settings}
The tone map $\mathcal{T}$ uses $\mu = 5000\,\rho/64$ and maps the radiance $s = 1.05\,\rho$ to $1$.
Readings at or above $y_{\mathrm{c}} = 0.98$ count as saturated; the margin below $1$ absorbs noise and the nonlinear response near the clipping level.
The solver runs $K = 64$ levels from $\sigma_1 = 1$ to $\sigma_K = 0.02$, with $\beta = 3000$ and $13$ Adam~\cite{kingma2014adam} steps per data step.
Before each Adam step, the variances of \cref{eq:weight,eq:flowvar} are evaluated at the current estimate; within the step they are held fixed and are not differentiated.
$J$ in \cref{eq:motion} is one sample per two pixels of the 99th-percentile motion during the long exposure.
The prior runs on $256 \times 256$ tiles that overlap by $64$ pixels and are blended with a Hann window.
For video, RAFT computes the backward flow between the initial estimates, downsampled by $2$, and flow below $0.5$ pixels is set to zero; $\sigma_{\mathbf{u}} = 3$ pixels, where one pixel is one Bayer cell.
Consecutive frames are solved together, each with its own data term but with shared prior noise.
All settings are chosen once and used for every dataset; none is tuned per scene.
\begingroup\renewcommand{\thetable}{D3}
\begin{table*}[t]
  \centering
  \caption{\textbf{Video results with all metrics} (synthesized). \Cref{tab:video} of the main paper on the ten rendered videos with all metrics. $|\Delta\log_2|$ is the log-radiance error in stops in dark, mid, and bright regions. The best, second-best, and third-best results are shown in \textcolor{bestgreen}{\textbf{green}}, \textcolor{secondorange}{\textbf{orange}}, and \textcolor{thirdyellow}{\textbf{yellow}}, respectively.}
  \label{tab:supp_video_full}
  \small
  \setlength{\tabcolsep}{3.4pt}
  \begin{tabular}{llccccccccc}
    \toprule
    & & & & & \multicolumn{3}{c}{$|\Delta\log_2|$\,$\downarrow$} & \multicolumn{3}{c}{No reference} \\
    \cmidrule(lr){6-8} \cmidrule(lr){9-11}
    Method & Input & PSNR-PU\,$\uparrow$ & JOD\,$\uparrow$ & LPIPS\,$\downarrow$ & Dark & Mid & Bright & DOVER\,$\uparrow$ & MUSIQ\,$\uparrow$ & CLIPIQA\,$\uparrow$ \\
    \midrule
    \rowcolor[gray]{0.87}
    DiffHDR~\cite{yu2026diffhdr} & LDR & 19.29 & 5.843 & 0.202 & 0.426 & 0.228 & 0.385 & \third{0.357} & \third{45.28} & \third{0.292} \\
    \rowcolor[gray]{1.0}
    \citet{tedla2026generating} & LDR & 20.04 & 5.849 & 0.203 & 0.427 & 0.229 & 0.361 & \second{0.363} & 43.53 & 0.285 \\
    \rowcolor[gray]{0.87}
    HDRFlow~\cite{xu2024hdrflow} & Alternating & \second{23.86} & \third{6.655} & \second{0.182} & \second{0.389} & \second{0.180} & \second{0.227} & 0.341 & \second{49.05} & \second{0.296} \\
    \rowcolor[gray]{1.0}
    \citet{choi2017reconstructing} & Coded (row) & \third{23.20} & \second{6.894} & 0.223 & 0.439 & 0.229 & \third{0.231} & 0.260 & 42.28 & 0.185 \\
    \rowcolor[gray]{0.87}
    \citet{dai2025single} & Coded (pixel) & 22.93 & 6.654 & \third{0.196} & \third{0.402} & \third{0.215} & 0.241 & 0.255 & 43.93 & 0.208 \\
    \rowcolor[gray]{1.0}
    \textbf{Ours} & Coded (zig-zag) & \best{26.95} & \best{7.937} & \best{0.119} & \best{0.216} & \best{0.123} & \best{0.115} & \best{0.492} & \best{62.85} & \best{0.328} \\
    \bottomrule
  \end{tabular}
\end{table*}
\endgroup
\section{Full quantitative results}
\label{sec:supp_tables}
\Cref{tab:supp_image_full,tab:supp_video_full} extend \cref{tab:image,tab:video} with more metrics: \cref{tab:supp_image_full} adds SSIM-$\mu$, PSNR-$l$, and MS-SSIM-$\mu$, and \cref{tab:supp_video_full} adds DOVER, MUSIQ, and CLIPIQA.
Our method is best on every metric in both tables.

\section{Additional image results}
\label{sec:supp_image}
\begin{figure*}[p]
  \centering
  \includegraphics[width=0.9\textwidth]{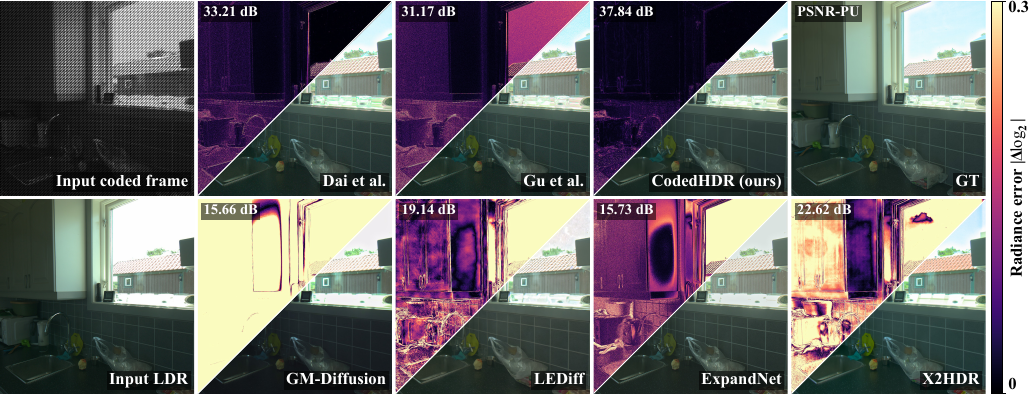}
  \caption{\textbf{SI-HDR scene 006} (synthesized).}
  \label{fig:supp_img006}
\vspace{0.6em}
  \includegraphics[width=0.9\textwidth]{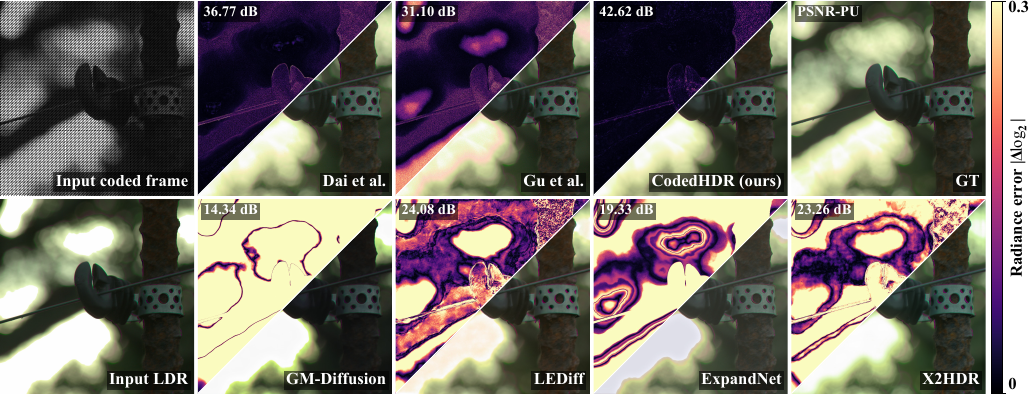}
  \caption{\textbf{SI-HDR scene 041} (synthesized).}
  \label{fig:supp_img041}
\vspace{0.6em}
  \includegraphics[width=0.9\textwidth]{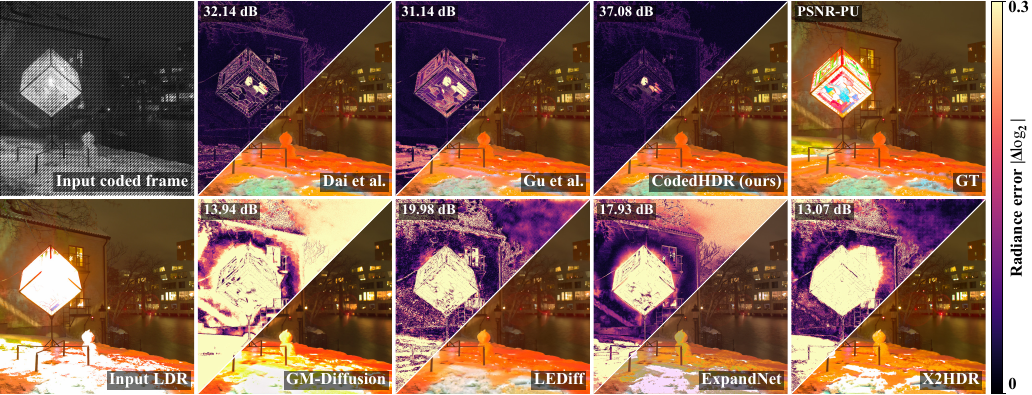}
  \caption{\textbf{SI-HDR scene 177} (synthesized).}
  \label{fig:supp_img177}
\end{figure*}

\begin{figure*}[p]
  \centering
  \includegraphics[width=0.9\textwidth]{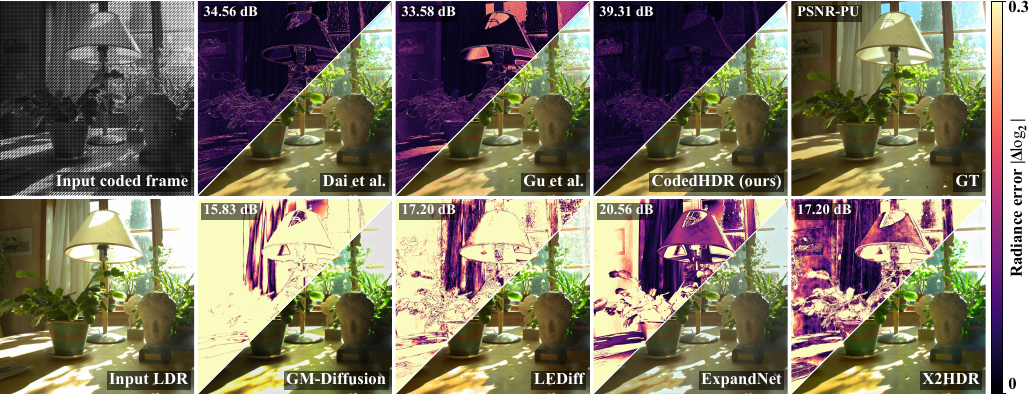}
  \caption{\textbf{SI-HDR scene 124} (synthesized).}
  \label{fig:supp_img124}
\vspace{0.6em}
  \includegraphics[width=0.9\textwidth]{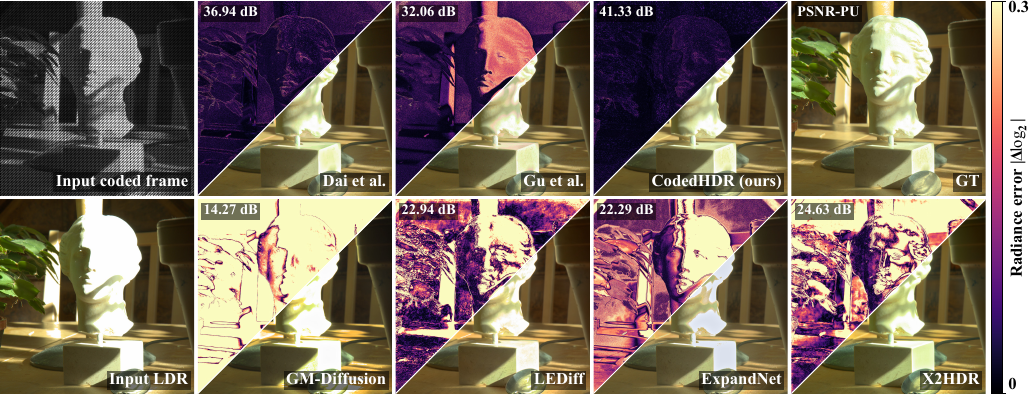}
  \caption{\textbf{SI-HDR scene 125} (synthesized).}
  \label{fig:supp_img125}
\vspace{0.6em}
  \includegraphics[width=0.9\textwidth]{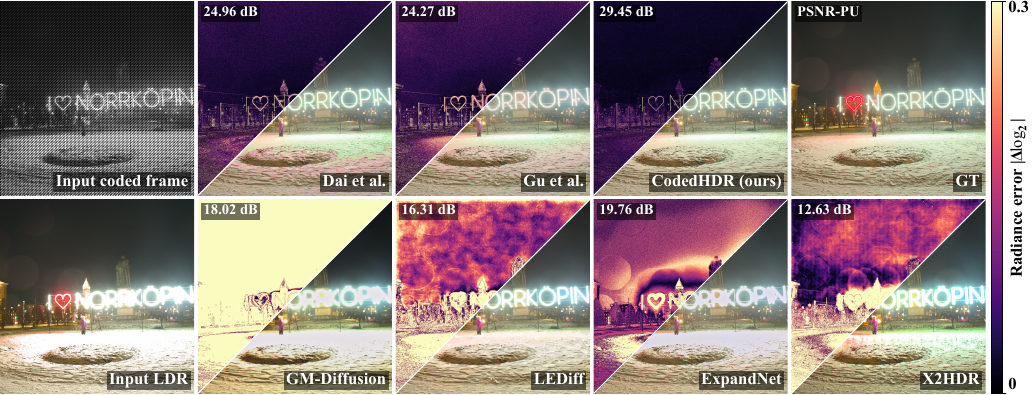}
  \caption{\textbf{SI-HDR scene 159} (synthesized).}
  \label{fig:supp_img159}
\end{figure*}

\Cref{fig:supp_img006,fig:supp_img041,fig:supp_img177,fig:supp_img124,fig:supp_img125,fig:supp_img159} show six more SI-HDR scenes in the layout of \cref{fig:qual_image}.
On all six scenes, \method\ has the highest PSNR-PU.
The closest is \citet{dai2025single}, which also uses a coded frame, at $4.4$ to $5.9$\,dB below ours.
The four methods with an sRGB input score $12.6$ to $24.6$\,dB because they cannot recover highlights that are clipped in their input.

\section{Additional video results}
\label{sec:supp_render}
\begin{figure*}[p]
  \centering
  \includegraphics[width=\textwidth]{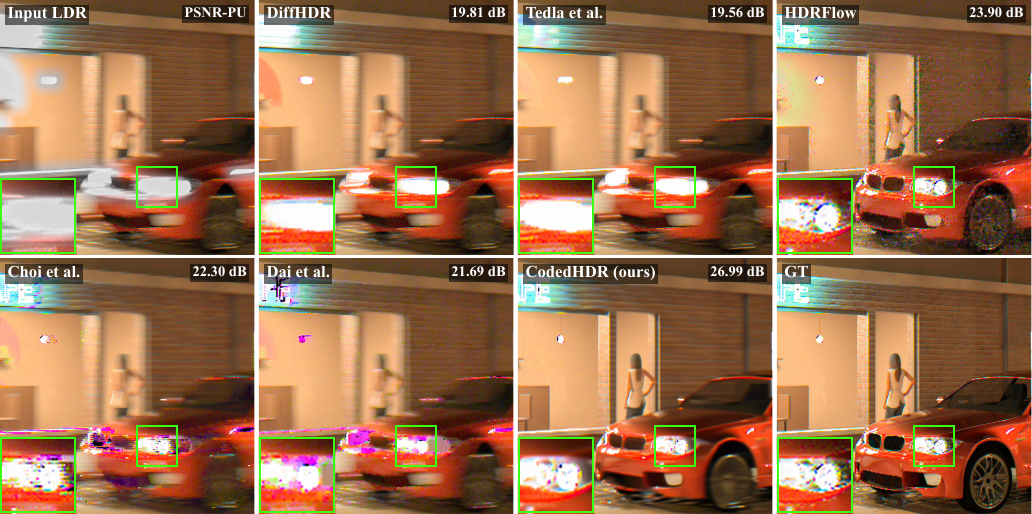}
  \caption{\textbf{Night street with a passing car} (synthesized). Another frame of the video of \cref{fig:video}, at a larger size. Insets enlarge the green box; each value is the PSNR-PU over the whole video.}
  \label{fig:supp_video_large}
\vspace{1.2em}
  \includegraphics[width=\textwidth]{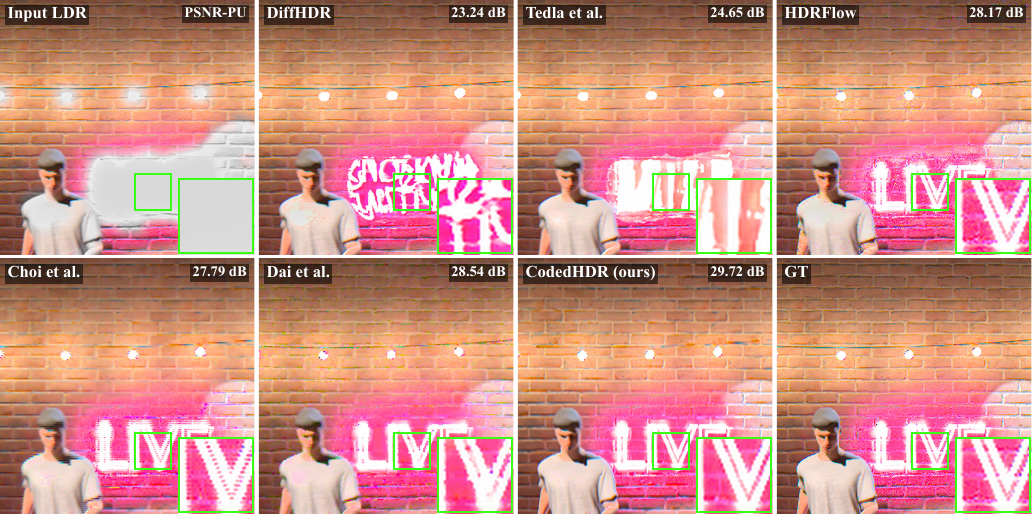}
  \caption{\textbf{Stage with a neon sign} (synthesized). A frame of a second rendered video. Insets enlarge the green box; each value is the PSNR-PU over the whole video.}
  \label{fig:supp_video_stage}
\end{figure*}

\Cref{fig:supp_video_large,fig:supp_video_stage} show two more rendered results: another frame of the night street of \cref{fig:video}, taken as the car approaches, and a stage with a neon sign.
As in the main paper, the LDR-to-HDR video methods hallucinate the highlights clipped in their input, in the green boxes: DiffHDR~\cite{yu2026diffhdr} and \citet{tedla2026generating} leave the clipped headlight flat white and replace the clipped neon sign with letters that are not in the scene.
\citet{choi2017reconstructing} and \citet{dai2025single} leave colored artifacts on the moving car, and HDRFlow~\cite{xu2024hdrflow} leaves noise.
Ours stays closest to the reference and has the highest PSNR-PU on both videos ($26.99$ and $29.72$\,dB).
Over all ten videos (\cref{tab:supp_video_full}), ours is also best on the three no-reference metrics, which judge how natural the frames look without a reference: DOVER $0.492$, MUSIQ $62.85$, and CLIPIQA $0.328$, against at most $0.363$, $49.05$, and $0.296$ for the other methods.
\parnobf{Motion uncertainty}
Without the term of \cref{eq:flowvar}, long readings with a wrong motion-aware prediction keep their full weight and blur moving content (\cref{fig:supp_nu}); over the ten videos, PSNR-PU drops from $26.95$ to $26.68$\,dB and LPIPS rises from $0.119$ to $0.155$, at a similar JOD.
Without the motion model of \cref{eq:motion}, every long reading is predicted from a static frame, and the moving car and the panned bookshelf smear further.
\parnobf{Temporal flicker}
PU-TF~\cite{tedla2026generating} measures flicker as one minus the mean absolute change between consecutive PU21-encoded frames, divided by $255$.
It counts every change as flicker, so on videos where the camera pans and objects move it mostly measures motion, and a method that blurs the motion scores higher than the reference itself.
We therefore compute PU-TF only on static pixels, where the reference changes by less than one PU21 unit between frames (about $15\%$ of pixels); any change there is flicker.
We also report tPU, the mean absolute difference between the frame-to-frame change of the result and that of the reference, in PU21 units; subtracting the reference change removes the motion, and the reference scores $0$.
Ours flickers least on both metrics (\cref{tab:flicker}), on each of the ten videos.
\begin{table}[t]
  \centering
  \caption{\textbf{Temporal flicker} (synthesized). PU-TF on static pixels and tPU, mean over the ten rendered videos.}
  \label{tab:flicker}
  \small
  \begin{tabular}{lcc}
    \toprule
    Method & PU-TF (static)\,$\uparrow$ & tPU\,$\downarrow$ \\
    \midrule
    Reference & 0.9981 & 0 \\
    \midrule
    DiffHDR~\cite{yu2026diffhdr} & 0.9747 & 16.61 \\
    \citet{tedla2026generating} & 0.9741 & 16.49 \\
    HDRFlow~\cite{xu2024hdrflow} & 0.9737 & 13.48 \\
    \citet{choi2017reconstructing} & 0.9824 & 13.17 \\
    \citet{dai2025single} & 0.9797 & 13.96 \\
    Ours & \best{0.9895} & \best{7.33} \\
    \bottomrule
  \end{tabular}
\end{table}

\section{Additional real-capture results}
\label{sec:supp_real}
\begin{figure*}[p]
  \centering
  \includegraphics[width=0.88\textwidth]{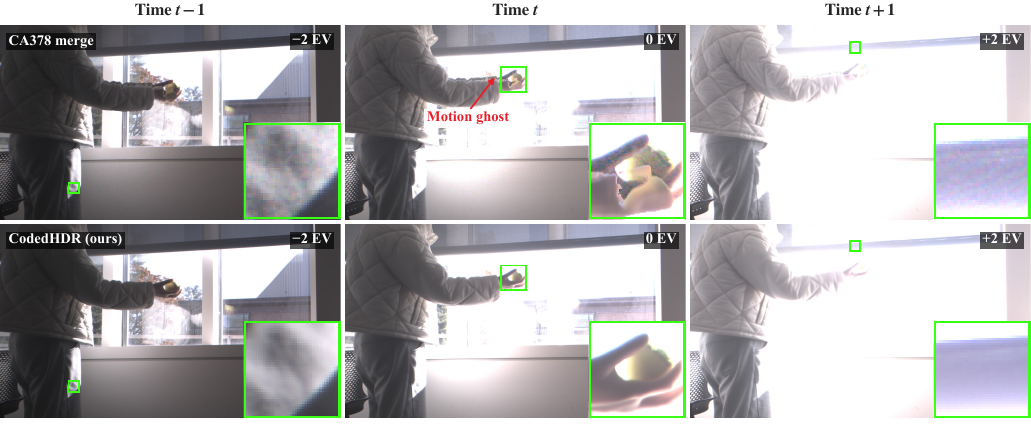}
  \caption{\textbf{Tossing and catching a ball} (real-captured, $52$\,fps). Top: CA378 merge; bottom: ours.}
  \label{fig:supp_real_ball}
\vspace{0.6em}
  \includegraphics[width=0.88\textwidth]{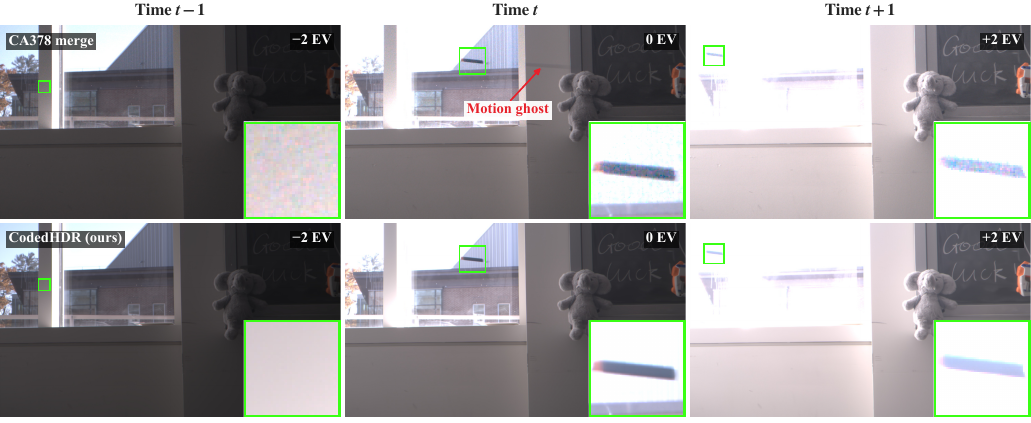}
  \caption{\textbf{Bullet from a toy gun} (real-captured, $52$\,fps). Top: CA378 merge; bottom: ours.}
  \label{fig:supp_real_bullet}
\vspace{0.6em}
  \includegraphics[width=0.88\textwidth]{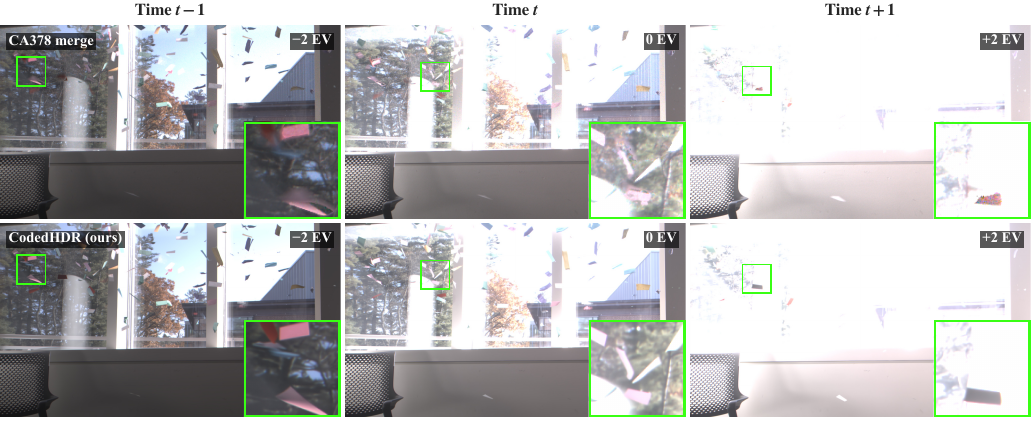}
  \caption{\textbf{Confetti} (real-captured, $52$\,fps). Top: CA378 merge; bottom: ours.}
  \label{fig:supp_real_confetti}
\end{figure*}

\begin{figure*}[p]
  \centering
  \includegraphics[width=0.88\textwidth]{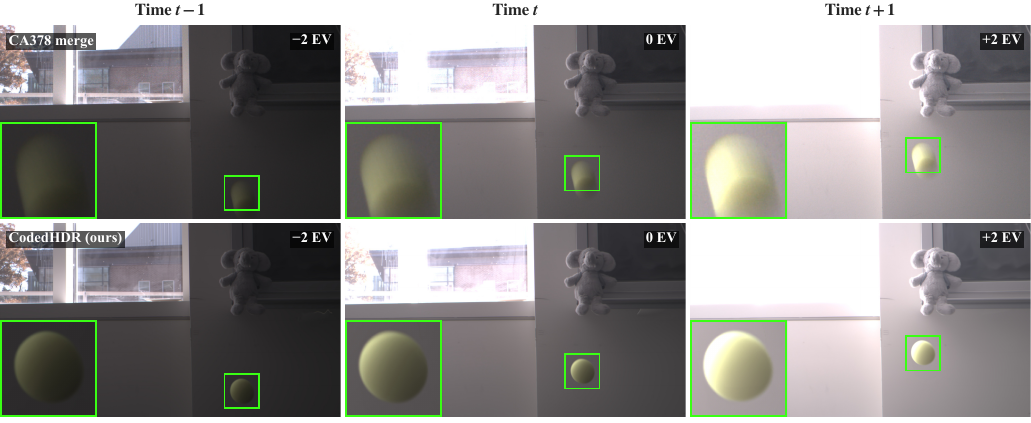}
  \caption{\textbf{Bouncing ball} (real-captured, $52$\,fps). Top: CA378 merge; bottom: ours.}
  \label{fig:supp_real_bounce}
\vspace{0.6em}
  \includegraphics[width=0.88\textwidth]{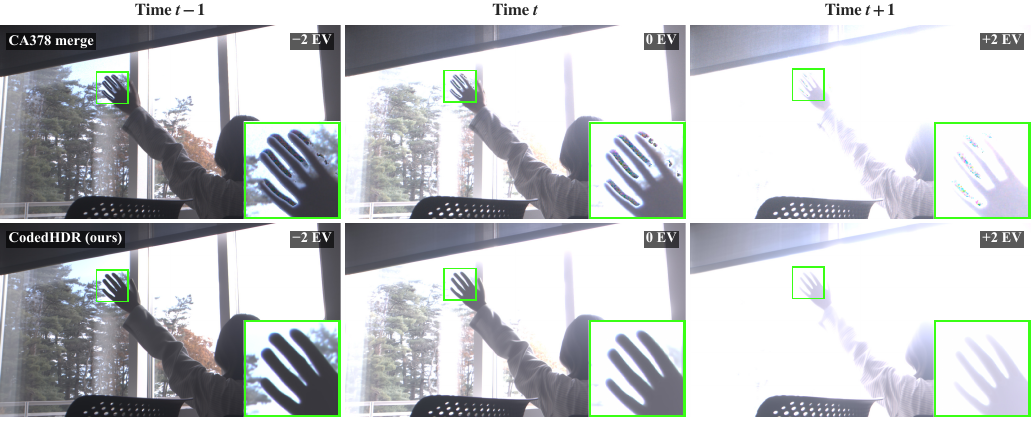}
  \caption{\textbf{Waving in front of a bright window} (real-captured, $52$\,fps). Top: CA378 merge; bottom: ours.}
  \label{fig:supp_real_wave}
\vspace{0.6em}
  \includegraphics[width=0.88\textwidth]{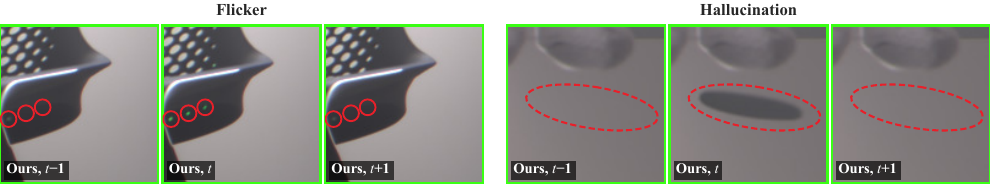}
  \caption{\textbf{Failure cases} (real-captured, $52$\,fps). Ours at frames $t-1$, $t$, and $t+1$. Left: flicker; red circles mark three dots on the chair edge. Right: hallucination; the dashed ellipse marks where the short readings place the dart at frame $t$.}
  \label{fig:supp_failures}
\end{figure*}

\begin{table}[t]
  \centering
  \caption{\textbf{No-reference metrics} (real-captured). All $27$ SME videos.}
  \label{tab:real}
  \small
  \begin{tabular}{lccc}
    \toprule
    Method & DOVER\,$\uparrow$ & MUSIQ\,$\uparrow$ & CLIPIQA\,$\uparrow$ \\
    \midrule
    CA378 merge~\cite{centuryarks2019ca378} & 0.243 & 27.65 & 0.239 \\
    Ours & \best{0.355} & \best{33.84} & \best{0.368} \\
    \bottomrule
  \end{tabular}
\end{table}
Over all $27$ real videos, our method beats the CA378 merge on all three no-reference metrics (\cref{tab:real}).
\Cref{fig:supp_real_ball,fig:supp_real_bullet,fig:supp_real_wave} show the scenes of \cref{fig:compare_real} over three consecutive frames, and \cref{fig:supp_real_confetti,fig:supp_real_bounce} two more scenes.
The merge doubles the hand, the ball, and the falling confetti, leaves a trail behind the bullet, and breaks up the fingers and the bouncing ball; ours shows each moving object once.
\parnobf{Seed variance}
The prior step draws random noise (\cref{eq:pstep}), so we rerun our method on a $7$-frame segment of each real video with three random seeds.
Averaged over the videos, DOVER, MUSIQ, and CLIPIQA are $0.370 \pm 0.002$, $34.24 \pm 0.02$, and $0.381 \pm 0.0004$ (mean $\pm$ standard deviation over the seeds); the spread is at least $40$ times smaller than the gap to the CA378 merge on the same segments.
Per pixel, the standard deviation of the log radiance over the seeds is $0.016$ stops on average, about $1\%$.
The differences concentrate on fast-moving objects such as fan blades, whose short readings are noisy, and static regions are nearly identical.
\parnobf{Failure cases}
\Cref{fig:supp_failures} shows two failures, each over three consecutive frames of ours.
Left: three small dots on the chair edge (red circles) appear clearly only at frame $t$, and in green; at $t-1$ and $t+1$ they are faint or missing.
The dots cover only a few photosites, so the readings barely constrain them, and since each frame has its own data term, the prior can resolve them differently from frame to frame.
Right: a fast dart flies over a dim wall.
At frame $t$, the short readings place the dart inside the dashed ellipse, but they are too noisy to fix its color and shape, so the prior fills in a smooth grey blob; at $t-1$ and $t+1$, the dart is elsewhere and the wall is empty.


\end{document}